\pdfoutput=1
\documentclass{article}
\usepackage{iclr2027_conference,times}

\usepackage{amsmath,amsfonts,bm}

\def\eqref#1{equation~\ref{#1}}

\def\1{\bm{1}}

\DeclareMathAlphabet{\mathsfit}{\encodingdefault}{\sfdefault}{m}{sl}
\SetMathAlphabet{\mathsfit}{bold}{\encodingdefault}{\sfdefault}{bx}{n}

\usepackage{algorithm}
\usepackage{algpseudocode}
\usepackage{hyperref}
\hypersetup{colorlinks=true,linkcolor=[rgb]{0.0,0.2,0.6},citecolor=[rgb]{0.0,0.2,0.6},urlcolor=[rgb]{0.0,0.2,0.6}}
\usepackage{url}
\usepackage{booktabs}
\usepackage{graphicx}
\usepackage{flafter}
\usepackage[section]{placeins}
\usepackage{xcolor}
\usepackage{float}
\usepackage{tabularx}

\newcommand{\lroneacc}{87.35}
\newcommand{\lronemae}{0.0448}
\newcommand{\lroned}{$-2.85$ $[-3.07, -2.63]$}
\newcommand{\lroneagr}{79.13}
\newcommand{\lrtwoacc}{89.05}
\newcommand{\lrtwomae}{0.0389}
\newcommand{\lrtwod}{$-1.15$ $[-1.33, -0.96]$}
\newcommand{\lrtwoagr}{79.78}

\title{LagFormer: regressing periods from sparse, irregularly sampled series}

\author{Tejas Lohia$^{1,2,*}$, Matthew Graham$^{2}$, Andrew Drake$^{2}$, Ashish Mahabal$^{2,*}$ \\
\normalfont $^{1}$Indian Institute of Technology Gandhinagar, India \\
\normalfont $^{2}$California Institute of Technology, Pasadena, CA, USA
}

\iclrfinalcopy

\begin{document}

\maketitle
\lhead{Preprint. Under review at ICLR 2027.}
\begingroup
\renewcommand{\thefootnote}{}
\footnotetext{$^{*}$Equal contribution.\\ Correspondence: \texttt{tejas.lohia@iitgn.ac.in}, \texttt{aam@astro.caltech.edu}.}
\endgroup

\begin{abstract}
Period estimation for irregularly sampled series is usually a search over trial
frequencies, on a grid whose density grows with record length and whose highest
peak can be a harmonic of the true period. Several learned estimators take such
frequency-resolved inputs and inherit the same grid. We introduce LagFormer,
which identifies the period from self-similarity on a logarithmic lag axis,
where a fixed relative resolution suffices. An exact correlogram bins every pair
of observations by time difference, handling arbitrary sampling without
interpolation, and compares observed values alongside channels learned by a
transformer. Since each period bin spans a whole number of lag bins, every
candidate period's multiples lie at fixed lag offsets, which a harmonic comb
gathers for a network outputting a distribution over log-period. A local
refinement sharpens the estimate within the selected harmonic. Trained only on
synthetic series that replay real sampling and noise, LagFormer finds the period
within 10\% on 90.2\% of held-out synthetic series, against 69.3\% for a
Lomb--Scargle periodogram and 85.0\% for PDM, without a fine global frequency search. On real survey time series it
agrees with the catalogue period on 80.6\%, and among series where LagFormer and the published period select the same multiple, LagFormer's period produces a tighter overlay of repeated cycles in 51.9\% of cases. Code is available at \url{https://github.com/AshishMahabal/LagFormer}.
\end{abstract}

\section{Introduction}
\label{sec:intro}

Estimating the period of a recurring signal from irregularly sampled
observations is usually posed as a search, in which a fit statistic is
evaluated over a grid of trial frequencies and the best scoring point is
returned~\citep{Lomb1976,Scargle1982,VanderPlas2018}. The grid has to be finer
than the response it is looking for, which has relative width about $P/T$ for a
period $P$ over a record spanning a time $T$, so a longer record demands a denser
grid. For the records used here that translates to about $10^6$ trial frequencies
per series. Density alone does not settle the question either, since the
strongest peak can belong to a multiple of the true period~\citep{Graham2013,VanderPlas2018}.

Periodicity is a form of self-similarity, and a series that repeats with period
$P$ returns to the same phase at lags $P$, $2P$, $3P$ and further multiples.
Asking where a series resembles itself is therefore an alternative to asking
which frequency fits it, and it requires no trial frequencies. The difficulty is
that the multiples which pin the period down lie far out, so the lag axis has to
span the whole record while still resolving periods thousands of times shorter
than it.
Covering that range at fine resolution takes a large number of log-spaced lags,
so the representation must store only a few values at each one. The correlogram
below is built to meet this constraint.

Accordingly, a transformer encoder~\citep{Vaswani2017} turns each observation into a small
multi-channel feature, with the normalised value kept as one of the channels,
and self-similarity is measured between those features as a function of lag, so
the cost of the axis is set by the number of channels and bins rather than by
what is stored about each pair. Unlike a raw value, which cannot distinguish a sharp signal feature from an outlier or noisy measurement, the learned feature incorporates temporal neighbours and reported uncertainty. The correlogram therefore compares observations by what they represent, reducing the influence of outliers that would otherwise contaminate every lag they touch. The gain over raw values grows as observations are corrupted, reaching 9.2 points of Acc$_{10}$ with 10\% outliers (Table~\ref{tab:stress}).
On a logarithmic lag axis the multiples of a
period are separated by fixed distances that do not depend on the period itself,
so a single pattern of offsets, which we call the harmonic comb, reads the
repeated structure of every period at once. The first stage identifies the period and its multiple to a fraction of a log-period bin, but aligning thousands of cycles over a multi-year record requires a relative precision of about $2\times10^{-5}$. A second, transformer-based stage therefore refines the estimate within the selected harmonic without choosing the period again.

We train on synthetic series that replay real sampling patterns and real noise
with known periods, and evaluate in two settings. On synthetic data the period
is known, so accuracy is measured directly. On real data we do not use the
catalogue period as truth, and ask instead which period best explains the
observations when the series is folded at it. LagFormer improves on the
periodogram in both settings without a fine frequency search,
and most remaining errors confuse a period with a small-integer
multiple of it (Appendix~\ref{app:errors}). The method uses no knowledge of what the series
measures.

Our contributions are as follows.
\begin{itemize}
    \item We formulate period estimation for irregularly sampled series as
    lag-domain inference, comparing learned per-observation features as a
    function of time lag, so that no fine trial-frequency grid is needed and
    the first stage never re-fits the observations at a trial period. Compressing the value axis into a small set of learned channels is what
    makes the lag axis long enough to carry the repeated structure the estimate
    relies on.
    \item We show that choosing the period bin width as an integer multiple of
    the lag bin width places every multiple of every period on the output grid
    at a constant offset, turning harmonic aggregation over exact lag
    statistics into a fixed gather with learned weights whose equal-weight
    special case aggregates value dispersion, akin to fold-based statistics.
    \item We evaluate on synthetic series with known periods and on real
    series, where the predicted period, the catalogue period and a classical
    periodogram are compared by how well each folds the observations. We report
    cost per series (Appendix~\ref{app:training}), the precision of the estimate inside its own output bin,
    and the structure of the errors that remain.
\end{itemize}

\section{Related Work}
\label{sec:related}

\textbf{Search over trial values.} The standard estimators evaluate a fit
statistic on a set of trial values and return the best scoring one. Least
squares spectral analysis fits a sinusoid at each trial frequency
\citep{Lomb1976,Scargle1982,VanderPlas2018}, and phase-binned methods fold at
each trial period and score the folded values by their dispersion
\citep{Stellingwerf1978}, an analysis of variance
\citep{SchwarzenbergCzerny1989} or their conditional entropy
\citep{Graham2013b}. Comparisons across these families \citep{Graham2013}
differ in the statistic but share the commitment to a grid, so resolution is
bought by grid density.

\textbf{Learned and frequency-domain estimators.} Networks have been trained to
score or rank candidate periods \citep{Estevez2010,Xu2022} and to regress the
period directly \citep{Claytor2022,Schochet2025}. Both direct regressors take a
frequency-resolved image of the series as input, a rebinned wavelet power
spectrum in one case and a periodogram computed over successive chunks of the
record in the other, so the trial grid moves into the input rather than
disappearing. Other regressors read the series itself, \citet{Blancato2022}
with a convolutional network and LightPred \citep{Kamai2025} with the
autocorrelation of the differenced series added, the input closest to ours,
although that autocorrelation is a fixed function of the values where we
correlate learned channels on an exact logarithmic lag axis and read them
through a harmonic comb. Frequency-domain sequence models place a grid in frequency by
construction \citep{Zhou2022,Dong2024}, and AmortizedPeriod \citep{Yu2024} identifies the periods of regularly sampled series. Encoders built for irregular sampling
\citep{Che2018,Rubanova2019,Shukla2021,Horn2020,Naul2018,DonosoOliva2023} target interpolation,
classification and forecasting, and do not expose the period.

\textbf{Lag-domain representations.} RepNet \citep{Dwibedi2020} and TransRAC
\citep{Hu2022} predict the period of a repeated action from the temporal
self-similarity of video frames, and Autoformer recovers lag correlations
through Fourier transforms \citep{Wu2021}, but all three assume uniformly
sampled frames or sequences. Irregular series have been summarised by
correlation functions that bin pairs of observations by lag
\citep{Edelson1988,Rehfeld2011} and by histograms of pairwise time and value
differences \citep{Mahabal2017}. We retain that pairwise view while learning the per-observation features, matching
a logarithmic lag grid to the period grid and accumulating the statistics
exactly without enumerating pairs.

\section{Method}
\label{sec:method}

\subsection{The problem, as the network sees it}

The input is a series of $n$ observations $(t_i, m_i, e_i)$, where $t_i$ is a
timestamp, $m_i$ is the observed value and $e_i$ is its reported measurement
error.

What makes the task hard is the sparsity of the sampling relative to the period.
In the held-out real series used here, the median series has 1{,}066 observations and spans 8{,}702 cycles of the signal, and 93\% of series have fewer observations than cycles. Interpolating between consecutive
observations cannot recover the waveform from so few, and evidence about the
period has to come instead from comparing observations separated by many
cycles.

\begin{figure}[ht]
    \centering
    \includegraphics[width=\textwidth]{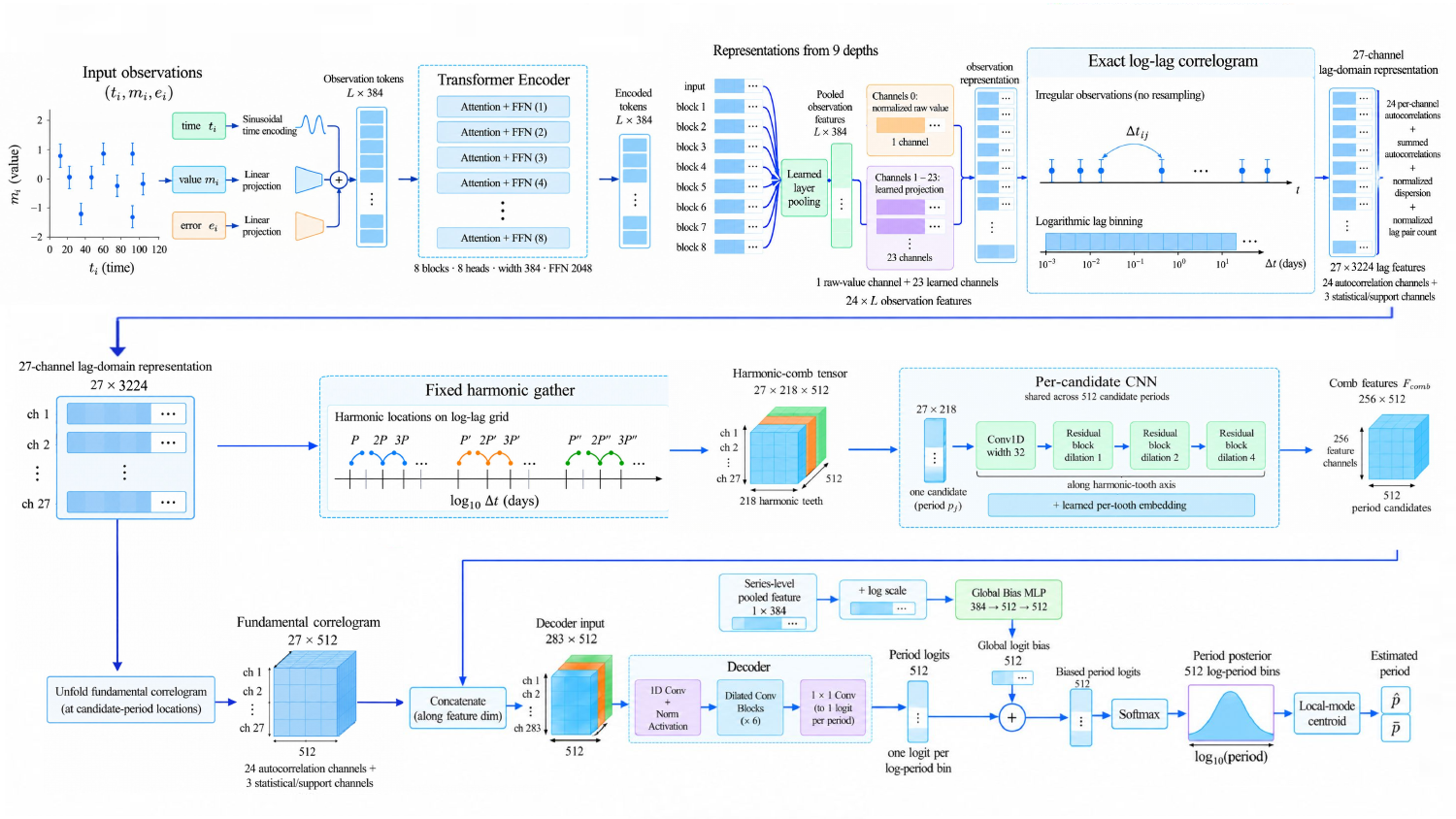}
    \caption{LagFormer first-stage architecture. A transformer encodes the
    irregular observations and pools representations across depth. An exact
    log-lag correlogram of the raw value and learned channels is gathered at
    fixed harmonic offsets for each output period bin. A shared comb network
    and decoder combine harmonic and fundamental-lag features to produce a
    posterior over log-period and a continuous estimate.}
    \label{fig:architecture}
\end{figure}

The target is a single scalar $y = \log_{10} P$, and the model outputs a
distribution over $y$ on a uniform grid of $N_P = 512$ bins of width $0.008$ over $0.01$--$120$ time units, so
that the resolution is uniform in relative terms. Figure~\ref{fig:architecture} provides an overview of the first-stage
estimator described below.

\subsection{Normalisation and tokens}
\label{sec:norm}

The model takes a fixed number of observations, $L = 1536$. A longer series,
as $16.7$ percent of the synthetic test series are, is restricted to a
contiguous window of $L$ of them, taken at a random offset in training and from
the start of the record at evaluation, so its longest lag is set by that window
rather than by the full record. Shorter series are padded, and padded entries
enter no statistic.

Timestamps are taken relative to the first observation in the window. Values are
centred, and values and errors are divided by a per-series scale $s$, a root mean
square computed after clipping extreme points. $\log_{10} s$ reaches the output
only through Section~\ref{sec:dec}. Below, $m_i$ and $e_i$ denote the normalised
value and error.

Each valid observation becomes one token
\begin{equation}
x_i = \mathrm{PE}(t_i) + W_m\, m_i + W_e \log e_i ,
\end{equation}
where $\mathrm{PE}$ encodes the timestamp with sinusoids~\citep{Vaswani2017,DonosoOliva2023} at $d/2$ log-spaced
frequencies, with periods from $0.002$ to $1000$ time units, which locate each
observation in time and are not searched over, and $W_m$ and $W_e$ are learned
projections of the normalised value and the log of the normalised error.
Temporal position is carried entirely by this encoding, with no learned
position index.

\subsection{Encoder and layer pooling}
\label{sec:enc}
\label{sec:pool}

The tokens pass through eight identical attention blocks of width $d=384$, each
with 8 heads and a feed-forward inner width of 2048, using post-norm residuals
\citep{Vaswani2017} and layer normalisation \citep{Ba2016},
\begin{equation}
x \leftarrow \mathrm{LN}\big(x+\mathrm{Attn}(x)\big), \qquad
x \leftarrow \mathrm{LN}\big(x+\mathrm{FFN}(x)\big).
\end{equation}
Each observation attends to all others, allowing its feature to reflect its temporal neighbours and reported measurement error (Section~\ref{sec:intro}). No relative-time bias is added because the next stage measures dependence on lag explicitly. Since the most useful
representation for measuring this dependence is not known in advance, we follow
\citet{Peters2018} and learn a convex combination of the input embedding and the
outputs of all eight blocks,
\begin{equation}
z_i=\sum_{\ell=0}^{8}\mathrm{softmax}(\gamma)_\ell\,
x_i^{(\ell)}\in\mathbb{R}^d,
\end{equation}
where $x_i^{(\ell)}$ is observation $i$ after block $\ell$, with $\ell=0$ the
input embedding, and $\gamma\in\mathbb{R}^9$ is learned. The pooled feature is
used per observation to build the correlogram channels of
Section~\ref{sec:corr}, and averaged over the valid observations of a series to
supply the output-stage bias of Section~\ref{sec:dec}.

\subsection{Lag-domain correlogram}
\label{sec:corr}

The correlogram takes the place of the frequency search, mapping the
observations to a fixed-length record of how strongly the series agrees with
itself at each lag. No single lag determines the period, which is instead read from
the pattern across lags that Section~\ref{sec:comb} maps onto the period grid.

Pairs separated by a given lag are compared through a vector per observation,
\begin{equation}
u_i = \begin{bmatrix} m_i \\ W z_i \end{bmatrix} \in \mathbb{R}^{C},
\qquad W \in \mathbb{R}^{(C-1) \times d}, \qquad C = 24 ,
\end{equation}
whose first entry is the normalised value and whose remaining entries are a
learned linear map of the pooled feature $z_i$ of Section~\ref{sec:pool}.
Keeping $C$ small is what bounds the cost of the lag axis. Each channel is
centred over the valid observations of its series, and
$\sigma^2 = \frac{1}{n}\sum_i \lVert u_i \rVert^2$ is the total variance across
channels, which normalises everything below.

The multiples of a period are not equally informative. For a strictly periodic
series, observations separated by $\tau$ differ in phase by the fractional part of $\tau / P$,
so the same structure recurs at $kP$ for $k = 1, 2, 3, \dots$, with an absolute
width set by $P$ and not by $k$. A small period error displaces the $k$-th
multiple in proportion to $k$, so distant multiples constrain the period more
tightly. On a logarithmic lag axis that structure occupies an interval narrowing
as $1/k$, in the same coordinate as the period label, so its sharpness transfers
directly to the estimate. How far this remains useful depends on coherence and
on the number of sampled pairs at long lags.

The logarithmic axis allocates resolution by relative precision rather than by
absolute lag. A linear grid matching its resolution at the shortest lags would
need about $6 \times 10^{8}$ bins to reach the end of the lag axis. We use a lag bin width of
$w = 0.002$ in $\log_{10}$ lag, a relative width of about $0.46\%$, which is one
quarter of the period bin width $W = 0.008$ in $\log_{10}$ period (about $1.9\%$),
extended far enough past the period range to cover the multiples used in
Section~\ref{sec:comb}, which gives $n_{\mathrm{lag}} = 3224$. Because $W$ is an
integer multiple of $w$, each period bin lands exactly on a lag bin, which lets
Section~\ref{sec:comb} read the multiples at fixed index offsets.

For a lag bin $b = [\tau_b, \tau_{b+1})$, let $b(i)$ be the observations $j$
whose separation $t_j - t_i$ falls in $b$. Within a series we accumulate
\begin{equation}
S_{b,c} = \sum_i \sum_{j \in b(i)} u_{i,c}\, u_{j,c}, \qquad
N_b = \sum_i \lvert b(i) \rvert, \qquad
D_b = \sum_i \sum_{j \in b(i)} \lVert u_i - u_j \rVert^2 ,
\end{equation}
and from these form the curves the model reads,
\begin{equation}
\rho_c(\tau_b) = \frac{S_{b,c}}{(N_b + \kappa)\,\sigma^2}, \qquad
\delta(\tau_b) = \frac{D_b + 2\kappa\sigma^2}{2(N_b + \kappa)\,\sigma^2},
\qquad
\eta(\tau_b) = \frac{\log(1 + N_b)}{\log(1 + n)} .
\end{equation}
There is one $\rho_c$ per channel, together with their sum, so a series leaves
this stage as $C + 3$ curves of length $n_{\mathrm{lag}}$. Each $\rho_c$ measures
the self-similarity of channel $c$ at that lag, while the dispersion $\delta$
measures the separation of the full feature vectors. Irregular sampling can
leave stretches of the lag axis empty, so the last curve $\eta$ records how much
pair support each lag has, separating empty bins from bins with genuinely weak
self-similarity.

Expanding $\lVert u_i - u_j \rVert^2$ gives $\delta \approx 1 - \sum_c \rho_c$,
the standard relation between the variogram and the autocovariance of a
stationary process~\citep{Cressie1993}. For the raw-value channel, $\rho_0$ is the
slotted autocovariance used for irregular sampling~\citep{Edelson1988,Rehfeld2011},
normalised by the total variance across channels.
The representation therefore retains the classical second-order signal and adds
learned channels alongside it, and with $C = 1$, the raw-value channel alone, it
reduces to the classical autocorrelation, the case isolated in
Table~\ref{tab:ablation}. Fold-based dispersion statistics
\citep{Stellingwerf1978} are related to $\delta$, since folding at a trial
period aggregates the pairs near its multiples and therefore behaves like a
weighted combination of $\delta$ at those lags. Section~\ref{sec:comb} makes this
correspondence explicit.

A bin holding three pairs can dip as deeply as one holding three hundred, so
$\kappa = 4$ pseudo-pairs are added to every bin. Thin bins are pulled toward
$\rho \to 0$ and $\delta \to 1$ and empty bins are exactly neutral, so little
support produces a weak signal rather than a misleading one. Sorting by time
makes each $b(i)$ a contiguous range, so prefix sums evaluate the statistics
without enumerating pairs, and the result is exact within the lag bins, since
every ordered pair contributes to its bin with no interpolation and no
subsampling. The cost, $O(n \, n_{\mathrm{lag}} \, C)$, is linear in $n$ at a
fixed number of lag bins, whereas estimators that enumerate observation pairs~\citep{Edelson1988,Rehfeld2011}
grow as $O(n^2)$.

\subsection{Harmonic comb}
\label{sec:comb}

The correlogram is indexed by lag and the output by period, and the harmonic comb
maps each period bin to the lag locations of its multiples.

With the lag bin width $w = 0.002$ and the period bin width $W = 4w$ of
Section~\ref{sec:corr}, both measured from a common origin, bin $p$ represents
the period $P_p$ with $\log_{10} P_p = \lambda_0 + pW$. The $k$-th multiple of
$P_p$ sits at
\begin{equation}
\log_{10}(k P_p) \;=\; \lambda_0 + pW + \log_{10} k ,
\end{equation}
and dividing by $w$ and rounding to the nearest bin gives the index
\begin{equation}
\mathrm{idx}(k, p) \;=\; 4p + o_k, \qquad
o_k \;=\; \mathrm{round}\!\left(\frac{\log_{10} k}{w}\right),
\end{equation}
where the stride $4$ is the ratio $W/w$. Because $o_k$ depends only on $k$, the
same fixed offsets apply to every period bin. For each $P_p$ we read the
correlogram at $P_p$, $2P_p$, up to $KP_p$, giving
$M \in \mathbb{R}^{(C+3) \times K \times N_P}$, where $M[c, k, p]$ is curve $c$
at the $k$-th multiple of $P_p$.

The number of useful multiples is determined by the lag resolution. The relative
width of the feature at the $k$-th multiple is about $1/k$, or
$1/(k \ln 10)$ in $\log_{10}$ units. Once this falls below the lag bin width
$w$, the multiple can no longer be resolved as a separate feature, so
$k_{\max} \approx 1/(w \ln 10) \approx 218$ and we use $K = 218$, where a lag grid equal to the period grid would have
allowed only $k_{\max} \approx 54$. The record sets a second limit, since a
multiple lying beyond it, or beyond the window of $L$ observations, has no pairs,
so the full comb applies only to periods below about $T/218$ and for longer
periods $\eta$ marks the unreached multiples as empty.

For each period bin $p$, the slice $M[:,:,p]$ holds the correlogram features at
its successive multiples, and the comb learns how to combine them across
channels and multiples. One special case uses only the raw-value correlation
$\rho_0$ and weights every multiple equally, giving $\sum_k \rho_0(k P_p)$. By
the relation of Section~\ref{sec:corr}, this is equivalent, up to constants that
do not depend on the period, to aggregating the value-channel dispersion over
the same multiples. Phase dispersion minimisation~\citep{Stellingwerf1978}, the PDM
baseline of our experiments, performs a similar aggregation over the multiples of a trial period, so the learned comb
generalises that fixed aggregation by choosing which channels and multiples to
emphasise.

A weighted sum over $(c, k)$ treats each multiple independently, but whether the
feature at one multiple is reliable depends on those next to it. We therefore
apply a convolutional network to each period bin's $(C+3) \times K$ slice,
with dilated convolutions~\citep{Yu2016} along $k$ that combine information from neighbouring
multiples. We also add a learned embedding of $k$ at the input, which lets the
network distinguish low multiples from high ones, since they differ in sharpness
and in the number of pairs supporting them.
All kernels have unit length along the period axis and the normalisation acts
within each $(k, p)$ position, so no two period bins are mixed at this stage, apart from one per-series scale applied to the whole correlogram before the gather,
and comparison across them is left to the decoder of Section~\ref{sec:dec}.
The channel and multiple axes are then flattened together, and a $1 \times 1$
convolution along the period axis reduces them to the decoder input
$F_{\mathrm{comb}} \in \mathbb{R}^{256 \times N_P}$.

\subsection{Decoder}
\label{sec:dec}

The comb summarises the correlogram across the multiples of each period, and
that aggregation can lose the local shape of the correlogram around the
fundamental. The decoder therefore receives, for each period bin, both the comb
summary $F_{\mathrm{comb}}$ and the uncompressed correlogram at the fundamental,
$M[:, 1, :] \in \mathbb{R}^{(C+3) \times N_P}$, in which neighbouring period
bins correspond to neighbouring lag bins, so that convolution along the period
axis can use that local structure. Concatenating the two gives
$256 + 27 = 283$ channels over $N_P = 512$ period bins.

A one-dimensional convolutional network with dilations along the period axis
maps this $283 \times N_P$ input to $N_P$ logits, one per period bin. Its
dilations, and two layers with taps at fixed period ratios from $1/5$ to $5$, are set so that a period together with its half, double, third and
triple falls within a single receptive field, where the choice among them is
made.

An MLP maps the series-level pooled feature of Section~\ref{sec:pool} and
$\log_{10} s$ to $N_P$ values added to the logits. Its output layer is
zero-initialised, and it is the only path by which the scale of a series
reaches the output.

The result is a distribution over the $N_P$ period bins, which form a
coarse set of candidates, scored by the network rather than tested one at a time
against the observations, and because they are evenly spaced in log-period their
resolution is fixed by the period rather than by the record length.

\subsection{Output distribution, loss and decoding}
\label{sec:out}
\label{sec:decoding}

We treat $y$ as a distributional regression target rather than a class label
\citep{Imani2018,Farebrother2024}, placing a Gaussian with a standard deviation
of two bins on $y$ and integrating it over each bin to give a soft target $t$,
against which the logits are trained by cross-entropy,
\begin{equation}
\mathcal{L}_{\mathrm{ce}} = - \sum_{p} t_p \, \log \mathrm{softmax}(z)_p .
\end{equation}
The soft target preserves the position of the label within a bin and avoids the
discontinuity a one-hot target creates at bin boundaries.

The soft target captures proximity in period, but it does not distinguish an
error at $2P$ from any other error at the same distance. Since a series with
period $P$ also repeats at its integer multiples, we add a hinge over the ratios
$R = \{1/2, 2, 1/3, 3\}$. Let $q(a)$ denote the log of the softmax mass within
two period bins of $a$, and define
\begin{equation}
\mathcal{L}_{\mathrm{harm}} = \frac{1}{|R|} \sum_{r \in R} \max\!\big(0, \; \mu + q(y + \log_{10} r) - q(y)\big).
\end{equation}
This encourages the mass around the labelled period to exceed the mass around
each ratio in $R$ by at least $\mu = 1$ nat, with ratios whose targets fall
outside the grid masked, and the total loss is
$\mathcal{L} = \mathcal{L}_{\mathrm{ce}} + 0.3\,\mathcal{L}_{\mathrm{harm}}$.

To reduce period imbalance, training samples series with probability
proportional to $\mathrm{count}(\mathrm{bin}(y))^{-\alpha}$, with
$\alpha = 0.5$, which is square-root sampling~\citep{Kang2020}. Because this changes the training prior, we add
$\tau \log \pi_{\mathrm{train}}$ to the logits at inference, a post-hoc logit adjustment~\citep{Menon2021}, where
$\pi_{\mathrm{train}}$ is the label distribution of the training split and $\tau$ is
set on validation.

A series that repeats every $P$ also repeats every $2P$, so the distribution can
carry more than one mode and an expectation over its full support can fall
between them. We therefore take the softmax centroid within eight bins of the
argmax, selecting one mode while keeping sub-bin precision.

\subsection{Second Stage: From identification to precision}
\label{sec:refine}
\label{sec:refinement}

A period is assessed by folding the time series at that period, which overlays all cycles on a common phase, and a clear fold requires the cycles to remain aligned. Across a record spanning thousands of cycles, even a small period error accumulates into phase drift and smears the fold, so the required precision is about 800 times finer than the first stage's 0.008-dex logarithmic period bins. LagFormer therefore uses two stages, with the first stage (Section~\ref{sec:out}) selecting the period and its multiple on the logarithmic period grid, and the second stage refining its value within a narrow band without revisiting that choice.

The refinement is therefore local. Starting from the first-stage estimate it
considers only a narrow band around it, dividing the record into equal chunks,
folding each at the current estimate and summarising it by the first Fourier
components of its folded profile. A slightly wrong estimate makes the phase of
that profile advance linearly from chunk to chunk, and the rate of advance gives
the correction. A trained network reads this phase advance and proposes
corrections, a small beam of the resulting candidates is carried forward, and
repeating the step a few times while narrowing the band sharpens the estimate,
a procedure we call the learned contraction. A Gauss--Newton polish~\citep{Nocedal2006} then fits an
eight-harmonic model of the folded profile to the whole record.

The refinement band contains no other multiple, so the second stage preserves the multiple selected by the first stage. It therefore serves as a precision step rather than a period finder. The second stage's architecture, training and precision at each step are given in Appendix~\ref{app:refine}.

\section{Data}
\label{sec:data}

We use time series from a public time-domain survey~\citep{Bellm2019}, which provides a demanding setting for period estimation. As discussed in the introduction, the series are much sparser than the cycles they span, with irregular sampling, nightly and seasonal gaps, widely varying signal-to-noise ratios, and differences in overall level and amplitude. Measurement noise is heteroscedastic within a series, and outliers also occur. The survey has observed millions of sources, many of which have published periods, with independent measurements from other surveys available for some, enabling evaluation at scale. Period finding on these data is well studied, so strong established methods serve as baselines, yet the survey remains an underused benchmark for learning periodicity from irregularly sampled time series.

The synthetic corpus is generated using the method of \citet{Anonymous2026tess} (Appendix~\ref{app:data}). Each series paints a waveform template onto the sampling pattern and noise of a real donor series at a known period, which is its only label. The split is by template, so test waveforms are unseen, while donors are shared across splits and sampling patterns are therefore not held out.

The real data are single-band forced-photometry time series \citep{Masci2023} from the public survey of \citet{Bellm2019}. Their catalogue periods, from the SCoPe release \citep{HealyZenodo}, were obtained from the same observations using a nested period search \citep{Healy2024} whose final choice maximises analysis-of-variance significance. At a fixed number of phase bins, this significance is a monotone function of PDM's $\theta$, so agreement with the catalogue indicates agreement between two estimators, not that either is correct. We retain the 174{,}337 of 555{,}973 labelled series whose catalogue period lies in the label range (0.03 to 119.7 time units) and whose fold has $\theta \leq 0.70$ at 15 phase bins (Section~\ref{sec:experiments}). This gate sets aside series in which no periodic signal stands out from the noise. Of the retained series, 17{,}129 are held out from the template pool, the donor pool and every population statistic used to build the synthetic corpus.

\section{Experiments}
\label{sec:experiments}

Synthetic results are reported on the template-disjoint test split and real
results on the held-out set of Section~\ref{sec:data}. The model is trained only
on synthetic series, and the checkpoint, $\tau$ and decoding rule, all fixed on
synthetic validation data, are carried to real series without fine-tuning or
recalibration. Three seeds vary the initialisation and data order on a single
split, and $\pm$ denotes the standard deviation
across them. Every comparison with a baseline is paired on the same series, with
$[\mathrm{lo}, \mathrm{hi}]$ its 95\% bootstrap interval~\citep{Efron1993} over 2{,}000 resamples.

\paragraph{Baselines.} The periodogram is the Lomb--Scargle implementation of \texttt{astropy}
\citep{Astropy2022,VanderPlas2018} with per-observation uncertainties. It searches periods
from 0.01 to 120 time units, slightly wider than the label range, at 5 samples
per peak, and returns the period of its highest peak. Phase dispersion
minimisation (PDM;~\citealp{Stellingwerf1978}), with ten phase bins, and
conditional entropy (CE;~\citealp{Graham2013b}), with ten phase bins and five value bins, search the
same range under the same rule, with frequency steps of $1/(5T)$ for the median
record length $T$ of each set, which gives 1{,}093{,}448 trial frequencies per
series on the held-out set and 1{,}026{,}744 on the synthetic test split. One learned baseline uses LagFormer's head and loss and
differs from it only in its input, the raw-value autocorrelation alone ($C=1$,
same corpus, same schedule), which isolates the representation. Three published
learned estimators are retrained on the same corpus (Appendix~\ref{app:learned}).
Two controls bound what the period
prior can supply, the mode of each family's training periods given
the true family, and LagFormer with values permuted among timestamps.

\paragraph{Metrics.} Let $\hat{P}$ be the estimated period and $P$ the
reference period. We report $\mathrm{Acc}_{10}$, the fraction with
$|\hat{P}/P-1|$ below 0.1, the harmonic-tolerant
$\mathrm{Acc}^{h}_{10}$, which also accepts $\hat{P}$ within 10\% of $P/2$ or
$2P$, and
$\mathrm{MAE}_{\log}=\mathrm{mean}\,|\log_{10}\hat{P}-\log_{10}P|$.
On synthetic series, accuracy against the true period is primary. On real series, fold quality is primary, while agreement with the catalogue period, itself an estimate, is secondary and reported as $\mathrm{Agr}_{10}$ and $\mathrm{Agr}^{h}_{10}$.

\paragraph{Fold quality.} On real series, the primary metric is the phase-binned dispersion statistic $\theta$ \citep{Stellingwerf1978}, computed with 18 phase bins and averaged over 80 shifts of the bin edges, with lower values indicating tighter folds. Of the bin counts from 10 to 30, 18 most often ranks two estimates of a
synthetic series by their distance from the true period. Since $\theta$ can favour a harmonic, such as half the period for two dips per cycle, and a search minimises $\theta$ on the points it is scored on, a tight fold does not show that a period is right. We therefore also test, without labels, whether a period $P$ is too short: if the series folded at $2P$ has significant odd harmonics (an $F$-test of harmonics $1,3,\dots,11$ of $1/2P$ against the even ones up to 12), its two halves differ and it does not repeat at $P$. The nominal $p<0.01$ fires on 21.5\% of synthetic series tested at twice their true period, so the threshold is set to a 1\% false-positive rate there; at the true period the test has 87\% power (Appendix~\ref{app:fp}).

\section{Results}
\label{sec:results}

\begin{table}[!h]
\centering
\footnotesize
\setlength{\tabcolsep}{2.5pt}
\renewcommand{\arraystretch}{0.9}
\caption{First-stage estimate. Synthetic columns give accuracy on the test split ($n = 60{,}227$) against the true period. Real columns give agreement with the catalogue period on the held-out set ($n = 17{,}129$), which is not a measure of accuracy since that period was itself found by a search (Section~\ref{sec:data}). LagFormer is the mean $\pm$ standard deviation over three seeds, and bold marks the best estimator in each synthetic column. Retrained on our corpus (Appendix~\ref{app:learned}): $^c$\citet{Claytor2022}, $^d$\citet{Schochet2025}, $^e$\citet{DonosoOliva2023}, $^f$with FAN layers \citep{Dong2024}.}
\label{tab:main}
\resizebox{\linewidth}{!}{%
\begin{tabular}{lcccccc}
\toprule
 & \multicolumn{3}{c}{Synthetic (accuracy)} & \multicolumn{3}{c}{Real (agreement)} \\
\cmidrule(lr){2-4}\cmidrule(lr){5-7}
 & Acc$_{10}$ & Acc$^{h}_{10}$ & MAE$_{\log}$ & Agr$_{10}$ & Agr$^{h}_{10}$ & MAE$_{\log}$ \\
\midrule
Periodogram               & 69.27 & 94.25 & 0.1093 & 72.28 & 96.44 & 0.0906 \\
PDM                       & 85.04 & \textbf{95.22} & 0.0617 & 82.75 & 97.14 & 0.0572 \\
CE                        & 82.16 & 93.34 & 0.0834 & 80.51 & 96.31 & 0.0671 \\
\midrule
ACF-input network ($C=1$) & 89.51 & 94.69 & 0.0379 & 81.00 & 95.68 & 0.0676 \\
Windowed-periodogram CNN$^{c,d}$ & 25.72 & 34.86 & 0.1945 & 20.82 & 30.73 & 0.1806 \\
Irregular-sampling encoder$^{e}$ & 16.43 & 24.87 & 0.3981 & 17.98 & 29.49 & 0.3022 \\
FAN encoder$^{f}$ & 17.07 & 25.59 & 0.3792 & 19.25 & 30.25 & 0.2791 \\
\midrule
Prior only                & 22.52 & 30.06 & 0.2466 & 22.21 & 29.17 & 0.2641 \\
LagFormer, shuffled times & 6.30  & 14.56 & 0.5971 & 9.19  & 18.09 & 0.4583 \\
\midrule
LagFormer & \textbf{90.17}{\scriptsize$\pm$0.08} & 94.65{\scriptsize$\pm$0.07} & \textbf{0.0360}{\scriptsize$\pm$0.0002} & 80.64{\scriptsize$\pm$0.12} & 95.57{\scriptsize$\pm$0.09} & 0.0690{\scriptsize$\pm$0.0004} \\
\bottomrule
\end{tabular}%
}
\end{table}

\paragraph{Accuracy on synthetic series.} Here the period is known independently, so Table~\ref{tab:main} measures accuracy directly. LagFormer is ahead of the three established classical searches on Acc$_{10}$ and MAE$_{\log}$, with paired intervals well clear of zero, and ahead of the periodogram by $+20.9$ points $[+20.6, +21.3]$. It also far outperforms the published learned estimators retrained on the same corpus. One of them uses LagFormer's own encoder, trained identically but with an MLP in place of the correlogram, comb and decoder (Appendix~\ref{app:learned}), and reaches only 16.43\%, showing that the encoder alone does not estimate periods and that the lag-domain readout makes period estimation possible. Under harmonic-tolerant scoring, the margin closes and PDM is ahead, indicating that PDM is particularly prone to picking a harmonic over the fundamental. The controls show that LagFormer learns periodic structure rather than memorising period distributions or sampling patterns. Nearly half of the remaining errors are at $P/2$ or $2P$. Appendix~\ref{app:errors} gives Acc$_{20}$ and gross errors.

\paragraph{Fold quality on real series.} The second stage cannot change the multiple selected by the first stage (Section~\ref{sec:refinement}), so accuracy evaluates the first stage, while fold quality evaluates the complete estimator. Since $\theta$ is biased toward harmonics of the true period (Section~\ref{sec:experiments}), fold tightness alone cannot rank the estimators, so we compare two periods only where they choose the same multiple. There, LagFormer's period folds more tightly than the catalogue period on $7{,}168 \pm 3$ series and less tightly on $6{,}587 \pm 24$ (Table~\ref{tab:fold}). On these series, the accumulated phase drift relative to the published period over the full record falls from a median of 10.3 cycles after the first stage to 0.007 cycles after the second. LagFormer's period also folds more tightly than PDM, CE and the periodogram at their own periods on 89.1\%, 89.7\% and 89.3\% of such series, and than the Catalina and Gaia periods on 87.3\% and 89.9\%. Raw $\theta$ counts also include wrong periods. On synthetic series, where the true period is known, 9.5\% of PDM's periods with $\theta<0.4$ are wrong, against 3.5\% of LagFormer's. On real series the true period is unknown, but the label-free test of Section~\ref{sec:experiments} removes periods the data prove too short. Among the remaining periods, LagFormer has the most series at $\theta<0.4$, 10{,}502 against 10{,}435 for the catalogue and 9{,}583 for PDM (Table~\ref{tab:fold}).

\begin{table}[H]
\centering
\footnotesize
\setlength{\tabcolsep}{4pt}
\renewcommand{\arraystretch}{0.9}
\caption{Fold quality on the same 17{,}129 held-out series (seed 42; $\theta$ at 18 bins and 80 shifts), each method at its own final period. Tighter and worse are counted against the catalogue period on the series where both choose the same multiple, since $\theta$ is biased toward shorter multiples. Too short counts series on which the data require twice the period (Section~\ref{sec:experiments}). The last column counts $\theta<0.4$ among periods not found too short.}
\label{tab:fold}
\begin{tabular}{lrrrrr}
\toprule
 & Tighter & Worse & $\theta<0.4$ & Too short & $\theta<0.4$, not too short \\
\midrule
Catalogue period & -- & -- & 11{,}866 & 1{,}553 & 10{,}435 \\
LagFormer & \textbf{7{,}167} & 6{,}588 & 11{,}600 & \textbf{1{,}154} & \textbf{10{,}502} \\
PDM & -- & -- & 11{,}540 & 2{,}228 & 9{,}583 \\
\bottomrule
\end{tabular}
\end{table}

\paragraph{Agreement on real series.} Agreement with the catalogue is the secondary metric (Section~\ref{sec:experiments}), on which LagFormer exceeds the periodogram by 8.4 points $[+7.6, +9.1]$, though the periodogram is slightly ahead under harmonic-tolerant scoring, as most of its disagreements are at half the catalogue period. The difference against CE is $+0.13$ $[-0.44, +0.73]$, an interval that includes zero. PDM is ahead by 2.11 points $[+1.54, +2.68]$, as expected because the catalogue period comes from a PDM-type search (Section~\ref{sec:data}, \citealp{SchwarzenbergCzerny1989}). A controlled test on synthetic series shows that this lead comes from the label source rather than greater accuracy, since changing only the reference labels from the true period to a phase-binned search (CE) turns PDM's 5.1-point deficit into a lead of 90.3 to 82.7 (Appendix~\ref{app:fp}).

\paragraph{Accuracy on real series.} We assess accuracy on real series using two tests that do not rely on labels from a PDM-type search on the same observations. LagFormer is the most accurate in both.

\emph{(i) Periods measured by other surveys.} Against independently measured periods from Catalina and Gaia DR3 on the same series (Table~\ref{tab:indep}), LagFormer leads all nine methods. Against Catalina, LagFormer achieves an Acc$_{10}$ of 41.5\%, compared with 28.4\% for PDM. The low absolute scores come mainly from contact binaries, 66\% of the sample, which Catalina lists at twice the period at which the series repeats (Appendix~\ref{app:fp}). Against Gaia DR3, LagFormer achieves an Acc$_{10}$ of 69.9\% compared with 64.5\% for PDM. Where Catalina and the catalogue overlap, LagFormer matches Catalina more often than the catalogue itself does, with 42.2\% against 31.8\%, which further shows that LagFormer is not simply reproducing the catalogue.

\emph{(ii) Periods the data prove too short.} If a series folded at $2P$ has significant odd harmonics, its two halves differ, so it does not repeat at $P$ and the period is too short (Section~\ref{sec:experiments}). Among the 17{,}129 held-out series, PDM's period is too short in 13.0\% of cases, compared with 6.7\% for LagFormer (Table~\ref{tab:fold}). When the two methods differ by a factor of two, the data require LagFormer's longer period on 1{,}291 series, compared with PDM's longer period on 31 (Table~\ref{tab:factor2}).

\begin{table}[!ht]
\caption{Ablations of selected components, first-stage estimate, seed 42, with $\tau$ tuned per run. $\Delta$ is the paired difference in synthetic Acc$_{10}$ from the full model with its 95\% bootstrap interval. The last column is held-out Agr$_{10}$. $\dagger$: also seeds 43, 44 (pooled seed noise 0.19 synthetic / 0.37 real).}
\label{tab:ablations}
\label{tab:ablation}
\centering
\small
\begin{tabular}{lcccc}
\toprule
 & \multicolumn{3}{c}{Synthetic} & Real \\
\cmidrule(lr){2-4}\cmidrule(lr){5-5}
 & Acc$_{10}$ & MAE$_{\log}$ & $\Delta$ & Agr$_{10}$ \\
\midrule
Full model ($K = 218$, $C = 24$)$^\dagger$ & 90.20 & 0.0358 & -- & 80.64 \\
\midrule
No comb CNN$^\dagger$ & 88.42 & 0.0427 & $-1.78$ $[-1.98, -1.58]$ & 80.69 \\
Raw values only ($C = 1$)$^\dagger$ & 89.51 & 0.0379 & $-0.69$ $[-0.86, -0.52]$ & 81.00 \\
\midrule
$K = 160$ & 90.12 & 0.0359 & $-0.08$ $[-0.24, +0.08]$ & 80.15 \\
$K = 96$ & 90.37 & 0.0356 & $+0.17$ $[+0.01, +0.33]$ & 80.44 \\
$K = 54$$^\dagger$ & 90.45 & 0.0351 & $+0.25$ $[+0.10, +0.42]$ & 80.13 \\
$K = 54$, lag bins $2\times$ wider & \lrtwoacc & \lrtwomae & \lrtwod & \lrtwoagr \\
$K = 54$, lag grid${=}$period grid & \lroneacc & \lronemae & \lroned & \lroneagr \\
\midrule
No harmonic hinge & 90.28 & 0.0358 & $+0.08$ $[-0.07, +0.23]$ & 80.59 \\
\bottomrule
\end{tabular}
\end{table}

\paragraph{Ablations.} Table~\ref{tab:ablations} removes one component at a time. Both removals hurt synthetic accuracy, and both concern how each lag is read.
Removing the comb CNN leaves only a linear weighting of the multiples and costs 1.78 points. Using raw values alone ($C=1$, the ACF-input network of Table~\ref{tab:main}) costs 0.69 points $[-0.86, -0.52]$ on clean synthetic series, where the learned channels mainly sharpen the estimate, lowering the median error on series both get within 10\% by $7\%$ $[6, 8]$ on synthetic and $9\%$ $[7, 10]$ against the catalogue on real series (Appendix~\ref{app:strata}). Their main value is robustness. Outliers and corrupted nights are frequent in sparse real time series, and there the gain grows to $+6.1$ points with 5\% outliers and $+9.2$ with 10\% (Table~\ref{tab:stress}). The lag grid decides which period is identified, since coarser lag bins cost $1.4$ and $3.1$ points against $K=54$. $K$ sets precision and reliability. The extra multiples make hits 20\% more precise, which Acc$_{10}$ does not count, and $K=218$ is more reliable than $K=96$ at low signal-to-noise and on all 174{,}337 real series (Appendix~\ref{app:fp}). In the second stage, the precision comes from the learned contraction, as starting the Gauss--Newton polish directly from the first-stage estimate leaves 4.7\% of held-out real series with $\theta<0.4$, compared with 67.7\% after the full second stage (Appendix~\ref{app:refine}).

\section{Conclusion}
\label{sec:conclusion}

LagFormer regresses a continuous period from irregularly sampled series,
reading self-similarity on a logarithmic lag axis where fixed offsets gather
each period's multiples. Binning observation pairs by time difference, it
needs no interpolation or regular cadence. Trained only on synthetic series,
its first stage is more accurate on synthetic data than dense searches over about $10^6$
frequencies at 2.7--16$\times$ lower median CPU cost. On real series, where it and the catalogue choose the same multiple, its refined period folds more tightly than the catalogue period on 7{,}168 series and less tightly on 6{,}587. It has half as many provably too-short periods as PDM and is the most accurate method against periods measured by other surveys. Recovering a period to a few parts per million from series typically
observed less than once per cycle, with no fine global search, is the central result.
Synthetic periods are drawn per family and independently of waveform shape, so any real link between shape and period is tested only on real series. The model assumes periodic input, its accuracy drops below about 300 observations, and for periods above $T/218$ fewer of its 218 multiples fit inside the record.

\subsection*{AI use statement}

We used generative AI tools during the preparation of this work to assist with
research discussion, methodological critique, experimental planning, and
manuscript drafting and editing. AI-assisted suggestions were reviewed and
verified by the authors, and all experimental results, analyses, mathematical
formulations, and scientific claims reported in this paper were independently
checked by the authors. The authors take full responsibility for the final
content of the paper.

\subsection*{Ethics statement}

This work uses astronomical photometry from a time-domain survey and a public
catalogue of variable-star periods \citep{Bellm2019,Masci2023,HealyZenodo}, together with synthetic series
built from them. It involves no human participants and no personal or sensitive
data, and we are not aware of a harmful use of a period estimator for stellar
light curves. The generator of the synthetic corpus is described in a separate
companion paper under review \citep{Anonymous2026tess}; this paper contributes the
estimator and its evaluation and uses that generator only to produce training
data. We have read and adhere to the ICLR Code of Ethics.

\subsection*{Reproducibility statement}

Section~\ref{sec:method} describes the model, Section~\ref{sec:data} describes the
training and test data, and Section~\ref{sec:experiments} gives the metrics, baselines
and evaluation sets. Appendix~\ref{app:training} lists every hyperparameter and the
training schedule, and Appendix~\ref{app:data} describes how the synthetic corpus is
built. Appendices~\ref{app:corr} and~\ref{app:refine} give the exact computation of the
correlogram and of the second stage, and Appendix~\ref{app:learned} explains how each
learned baseline was retrained. The catalogue periods are public \citep{HealyZenodo},
and the light curves are forced photometry of survey images \citep{Bellm2019,Masci2023}. The code for both stages, the configuration of every reported run, the list of held-out
series and the fold-quality evaluation (Table~\ref{tab:fold}) are available at
\url{https://github.com/AshishMahabal/LagFormer}. Every result states the seeds it uses.

\appendix
\clearpage

\section{Implementation and Training Details}
\label{app:training}

This section lists the settings of the first stage (Section~\ref{sec:method}), how
$\tau$ and the decoding rule were chosen, and how the cost of every estimator was
measured.

\paragraph{Training and model selection.} The three seeds share the configuration of
Table~\ref{tab:hparams}--\ref{tab:hparams-opt} and differ only in the seed, which sets the initialisation and
the order in which series are drawn. Validation $\mathrm{Acc}_{10}$ is computed on the
60{,}028 validation series every second epoch, and the checkpoint with the highest value
is kept, which is epoch 6 for seeds 42 and 43 and epoch 8 for seed 44. Training took
31{,}512\,s for seed 42 and 30{,}340\,s for seed 43 on one RTX 6000 Ada, and
42{,}722\,s for seed 44 on one RTX A6000.

\small
\renewcommand{\arraystretch}{1.2}
\setlength{\tabcolsep}{5pt}
\begin{table}[H]
\caption{First-stage settings (1/4): input and encoder. Identical for the three seeds;
the main text rounds $W$ and $w$ to $0.008$ and $0.002$.}
\label{tab:hparams}
\centering
\begin{tabular}{@{}p{0.24\linewidth}p{0.72\linewidth}@{}}
\toprule
Observations per series & $L=1536$; contiguous window, random offset in training, start of record at evaluation \\
Time encoding & sinusoids at $d/2=192$ log-spaced periods from $0.002$ to $1000$ time units \\
Encoder & 8 post-norm blocks \citep{Vaswani2017}, $d=384$, 8 heads, feed-forward 2048, dropout 0.1 \citep{Srivastava2014} \\
Observation dropout & 8\% of valid observations removed per series, training only \\
Layer pooling & softmax weights over the embedding and the 8 block outputs ($\gamma\in\mathbb{R}^9$), as in \citet{Peters2018} \\
\bottomrule
\end{tabular}
\end{table}

\begin{table}[H]
\caption{First-stage settings (2/4): correlogram and comb.}
\label{tab:hparams-corr}
\centering
\begin{tabular}{@{}p{0.24\linewidth}p{0.72\linewidth}@{}}
\toprule
Channels & $C=24$ (raw value and 23 learned) \\
Period grid & $N_P=512$ bins over $\log_{10}P\in[-2,\,2.08]$, $W=4.08/512=0.00797$ \\
Lag grid & $w=W/4=0.00199$, lags from $0.01$ to $2.65\times10^{4}$ time units, $n_{\mathrm{lag}}=3224$ \\
Shrinkage & $\kappa=4$ pseudo-pairs per lag bin \\
Comb & $K=218$ multiples; offsets $o_k=\mathrm{round}(\log_{10}k/w)$, largest $o_{218}=1174$;\newline
the $C+3$ curves are normalised per series (one mean and variance) before the gather \\
Comb CNN & $1\times1$ stem to width 32, learned embedding of $k$,\newline
3 residual blocks of kernel 3 along $k$ with dilations 1, 2, 4 \citep{Yu2016}, channel LayerNorm \citep{Ba2016}, GELU \citep{Hendrycks2016} \\
Comb output & $1\times1$ convolution to $F_{\mathrm{comb}}\in\mathbb{R}^{256\times N_P}$ \\
\bottomrule
\end{tabular}
\end{table}

\begin{table}[H]
\caption{First-stage settings (3/4): decoder and output.}
\label{tab:hparams-dec}
\centering
\begin{tabular}{@{}p{0.24\linewidth}p{0.72\linewidth}@{}}
\toprule
Decoder input & $256+27=283$ channels, GroupNorm \citep{Wu2018}, kernel-5 stem to width 256 \\
Harmonic taps & depthwise convolution with width-3 taps at ratios\newline
$\{\tfrac15,\tfrac14,\tfrac13,\tfrac25,\tfrac12,\tfrac23,\tfrac34,1,\tfrac43,\tfrac32,2,\tfrac52,3,4,5\}$,\newline
before and after the dilated stack \\
Dilated stack & 6 residual layers, kernel 5, dilations $1,2,\dots,32$, GroupNorm(8), GELU, dropout 0.1 \\
Series-level bias & MLP of the pooled feature and $\log_{10}s$, hidden 256, zero-initialised output \\
Soft target & Gaussian of standard deviation 2 bins integrated over each bin \citep{Imani2018} \\
Harmonic hinge & weight 0.3, margin $\mu=1$ nat, $R=\{\tfrac12,2,\tfrac13,3\}$, linear ramp over the first 15\% of steps \\
Decoding & softmax centroid within 8 bins of the argmax \\
\bottomrule
\end{tabular}
\end{table}

\begin{table}[H]
\caption{First-stage settings (4/4): optimisation.}
\label{tab:hparams-opt}
\centering
\begin{tabular}{@{}p{0.24\linewidth}p{0.72\linewidth}@{}}
\toprule
Optimiser & AdamW \citep{Loshchilov2019}, weight decay 0.05, gradient norm clipped at 1.0 \citep{Pascanu2013} \\
Learning rate & peak $7\times10^{-4}$ ($3.5\times10^{-4}$ for encoder parameters),\newline
linear warm-up over the first 5\% of steps, cosine decay to 0 \citep{Loshchilov2017} \\
Batch, epochs & 64 series, 8 epochs over 479{,}747 training series, random initialisation \\
Balanced sampling & weight $\propto\mathrm{count}^{-0.5}$ over 64 equal-width bins of $\log_{10}P$ \citep{Kang2020} \\
Weight averaging & exponential moving average, decay 0.999; averaged weights are evaluated \\
Precision & automatic mixed precision \citep{Micikevicius2018}; correlogram accumulated in fp32 with fp64 times \\
Parameters & 21{,}950{,}989 (encoder 17{,}346{,}688; correlogram, comb, decoder and bias 4{,}604{,}301) \\
\bottomrule
\end{tabular}
\end{table}
\renewcommand{\arraystretch}{1.0}

\paragraph{Choice of $\tau$ and decoding.}
After training, we choose both the prior-adjustment strength $\tau$ and the decoding
rule on the validation set. We evaluate $\tau\in\{0,0.25,0.5,0.75,1\}$ with two
decoding rules: the centroid of the bins around the highest-probability bin, and the
mean over the full predicted distribution. For seeds 42, 43, and 44, the best $\tau$
values are $0.5$, $0.75$, and $0.25$, respectively. Across the three validation sets,
these centroid choices give $94.42\%$ Acc$_{10}$, compared with $90.61\%$ for the
full-support mean. We therefore use centroid decoding, with $\tau$ selected separately
on validation for each seed.

\paragraph{Cost measurement.}
Table~\ref{tab:cost} reports processor time per series for each estimator and for each
stage of LagFormer. We draw 96 series at random (seed 0) from the real held-out set and
pass them one at a time through the code used to produce the reported predictions, moved
to the CPU. The measurements use 16 concurrent worker processes, each limited to one
thread, on a 32-core AMD Ryzen Threadripper 9970X; one warm-up series per process is
excluded. The periodogram, PDM and CE search the grid of Section~\ref{sec:experiments},
which contains 1{,}093{,}448 trial frequencies for this set, with one set of phase bins
as in Table~\ref{tab:main}. On the GPU, the first stage processes all 174{,}337 real
series in 516--522\,s per seed at batch size 128, including data loading, while the
learned contraction refines the 60{,}227 synthetic test series in 73--76\,s per
estimator at batch size 48.

On one CPU thread, the LagFormer first stage takes 1{,}339\,ms per series at the median,
compared with 3{,}586\,ms for the periodogram, 10.8\,s for PDM, and 21.0\,s for CE. The
learned contraction takes 80\,ms and the Gauss--Newton polish 6.4\,ms at the median, so
the full two-stage estimate takes about 1.43\,s, still $2.5\times$ faster than the
periodogram; the classical local periodogram zoom takes 297.3\,ms. Thus the LagFormer first stage is $2.7\times$
faster than the median periodogram search and $8\times$ and $16\times$ faster than PDM
and CE, respectively, and the periodogram is faster only on its fastest 10\% of runs.
PDM and CE show substantially wider timing variation with the number of observations.
On the CPU, the first stage reproduces the stored GPU estimates to within
$8\times10^{-4}$ in $\log_{10}P$ on all 96 series; the full timing distributions are
given in Table~\ref{tab:cost}.

\begin{table}[ht]
\caption{Processor time per series on one CPU thread, in milliseconds, over 96 real
held-out series (median and 10th and 90th percentiles). Classical searches above the
line, the stages of LagFormer and the classical local refinement below it. The
second-stage rows take the seed-42 first-stage estimate as input.}
\label{tab:cost}
\centering
\small
\begin{tabular}{lrrr}
\toprule
 & median & 10th pct. & 90th pct. \\
\midrule
Periodogram (fast, $\sim$10$^6$ trials) & 3{,}586 & 776 & 4{,}141 \\
PDM (10 phase bins) & 10{,}811 & 4{,}258 & 34{,}185 \\
CE ($10\times5$ bins) & 21{,}020 & 3{,}800 & 35{,}480 \\
\midrule
LagFormer first stage & 1{,}339 & 1{,}232 & 1{,}500 \\
Learned contraction (8 rungs) & 79.9 & 76.2 & 83.0 \\
Gauss--Newton polish (30 steps) & 6.4 & 4.8 & 8.2 \\
Local periodogram zoom ($3\times2{,}049$) & 297.3 & 203.0 & 411.7 \\
\bottomrule
\end{tabular}

\end{table}

\section{Correlogram Computation}
\label{app:corr}

This section gives the algorithm that evaluates Eq.~(5) of Section~\ref{sec:corr}
exactly without enumerating pairs, its cost, and its measured runtime.

Sorting the observations by time makes the partners of observation $i$ in lag bin
$b=[\tau_b,\tau_{b+1})$ a contiguous index range $[r_{i,b},\,r_{i,b+1})$, where
$r_{i,b}$ is the first index $j$ with $t_j\ge t_i+\tau_b$. Adjacent bins share an
endpoint, so each observation needs $n_{\mathrm{lag}}+1$ binary searches. With prefix
sums of the channel vectors, of their squared norms and of the valid-observation
indicator, every sum over a partner range is a difference of two prefix entries, and
Algorithm~\ref{alg:corr} accumulates $S_{b,c}$, $N_b$ and $D_b$ over all ordered pairs
with $t_j-t_i\in[\tau_b,\tau_{b+1})$. Each such pair enters its bin once, so the result
equals direct enumeration; padded slots are placed after every valid observation and
have no partners. The cost is $O(n\,n_{\mathrm{lag}}\log n)$ for the searches and
$O(n\,n_{\mathrm{lag}}\,C)$ for the accumulation, and memory is bounded by processing
the lag bins in chunks. Training uses a fused GPU kernel that evaluates the same sums.

\begin{algorithm}[ht]
\caption{Exact log-lag correlogram by prefix sums (one series).}
\label{alg:corr}
\small
\begin{algorithmic}[1]
\Require times $t_{1..n}$ sorted, centred channel vectors $u_{1..n}\in\mathbb{R}^C$, lag edges $\tau_{0..n_{\mathrm{lag}}}$
\State $Z_0\gets 0,\;Q_0\gets0,\;V_0\gets0$; \textbf{for} $j=1..n$: $Z_j\gets Z_{j-1}+u_j$, $Q_j\gets Q_{j-1}+\lVert u_j\rVert^2$, $V_j\gets V_{j-1}+1$
\For{$i=1..n$ \textbf{and} $b=0..n_{\mathrm{lag}}$}
  \State $r_{i,b}\gets\min\{j: t_j\ge t_i+\tau_b\}$ \Comment{binary search}
\EndFor
\For{$b=0..n_{\mathrm{lag}}-1$}
  \State $S_{b,:}\gets\sum_i u_i\odot(Z_{r_{i,b+1}}-Z_{r_{i,b}})$;\quad $N_b\gets\sum_i (V_{r_{i,b+1}}-V_{r_{i,b}})$
  \State $D_b\gets\sum_i\big[\lVert u_i\rVert^2(V_{r_{i,b+1}}-V_{r_{i,b}})+(Q_{r_{i,b+1}}-Q_{r_{i,b}})\big]-2\sum_c S_{b,c}$
\EndFor
\State \Return $S$, $N$, $D$, from which $\rho_c$, $\delta$ and $\eta$ follow by Eq.~(6)
\end{algorithmic}
\end{algorithm}

Table~\ref{tab:corrbench} compares Algorithm~\ref{alg:corr} with direct enumeration of
all ordered pairs on one CPU thread. The two implementations agree to within
$2.8\times10^{-6}$ relative error on $S$ and $D$ across the series used in this paper.
Direct enumeration is faster at $n=1536$ (185\,ms versus 260\,ms), because the number of
pairs, about $n^2/2$, is still smaller than $n\,n_{\mathrm{lag}}$. As $n$ grows, the
prefix-sum implementation becomes faster: at $n=3072$ it takes 591\,ms versus 716\,ms,
and at $n=12{,}288$ it takes 3.65\,s versus 11.1\,s.

\begin{table}[ht]
\caption{Correlogram time on one CPU thread for the production grid ($C=24$,
$n_{\mathrm{lag}}=3224$), median of 5 runs, for $n$ observations at uniformly random
times over 2{,}059 time units. ``Pairs'' counts ordered pairs whose lag falls on the
grid. Both implementations give the same statistics to the relative difference stated
in the text.}
\label{tab:corrbench}
\centering
\footnotesize
\begin{tabular}{rrrr}
\toprule
$n$ & pairs & prefix sums (ms) & enumeration (ms) \\
\midrule
128 & 8{,}128 & 25 & 2 \\
256 & 32{,}639 & 47 & 6 \\
512 & 130{,}814 & 90 & 22 \\
768 & 294{,}522 & 131 & 44 \\
1{,}024 & 523{,}767 & 173 & 85 \\
1{,}536 & 1{,}178{,}868 & 260 & 185 \\
3{,}072 & 4{,}717{,}009 & 591 & 716 \\
6{,}144 & 18{,}871{,}097 & 1{,}690 & 2{,}790 \\
12{,}288 & 75{,}490{,}619 & 3{,}654 & 11{,}148 \\
\bottomrule
\end{tabular}

\end{table}

\section{Second Stage: From Identification to Precision}
\label{app:refine}

This section specifies the second stage of Section~\ref{sec:refinement}: the observable,
the correction network and its training, the contraction schedule, the Gauss--Newton
polish, the precision after each step, a classical refinement in the same band, and the
accuracy of the full estimate.

\paragraph{Observable.}
A hypothesis is a frequency $f$ with a band half-width $b$ believed to contain the true
frequency. The record is divided into equal chunks of length $T_s=0.15/b$, adjusted so
that there are between 24 and 512 chunks. In chunk $c$, observations are folded at $f$
into 32 phase bins with weights $1/e_i^2$, and the first two Fourier coefficients of the
folded profile give $z_{c,h}$, $h\in\{1,2\}$. If the true frequency is $f+\epsilon$, then
$z_{c,h}\approx A_h\exp(2\pi i\,h\epsilon t_c)$, so the profile phase advances linearly
with the chunk time $t_c$. The network reads
\begin{equation}
S_{d,h}=\sum_c z_{c+d,h}\,\overline{z_{c,h}},\qquad d=1,\dots,32,
\end{equation}
whose phase is $2\pi h\,x\,\nu_d$, with $x=\epsilon/b\in[-1,1]$ and $\nu_d=0.15\,d$. The
unknown profile phase cancels in the product, leaving a ramp whose slope depends only on
the normalized frequency offset $x$. At the largest lag, $\nu_{32}=4.8$, the phase can
therefore wrap by up to $4.8$ cycles for $h=1$ and $9.6$ cycles for $h=2$.

\paragraph{Network.}
Each lag gives a token with 11 features: for each harmonic, the cosine, sine and angle
of $S_{d,h}$, together with its log amplitude relative to the mean over lags; these are
accompanied by $\nu_d$, the log pair count and a validity flag. A sinusoidal encoding of
$\nu_d$ at 8 frequencies is appended. A global token carries $\log_{10}P$, $\log_{10}T$,
$\log_{10}(bT)$, the rung index, $\log_{10}n$, and the fraction of valid lags, so that
the lag tokens themselves carry no period or record-length information. The sequence
consists of this global token, 24 learned query tokens, and the 32 lag tokens, and
passes through 6 pre-norm Transformer layers \citep{Xiong2020} ($d=256$, 8 heads, feed-forward width 1024,
GELU, dropout 0.1). Each query output gives one mixture component with weight logit
$a_k$, offset $x_k=\tanh(\cdot)\in[-1,1]$, and width
$\sigma_k=3\times10^{-4}+\operatorname{softplus}(\cdot)$, expressed in units of $b$;
the global output gives a logit $p$ that the band contains the truth. The network has
5{,}018{,}396 parameters.

\paragraph{Contraction.}
Each mixture component proposes a child hypothesis $f_k=f+x_kb$ with half-width
\begin{equation}
b_k=\min\{b,\max(4\sigma_kb,\,0.05/T)\},
\end{equation}
so the band can only contract and never becomes narrower than $0.05$ cycles over the
record. Children are ranked by their component score,
$\log\operatorname{softmax}(a)_k+\log\operatorname{sigmoid}(p)$, added to the score of
their parent, and a beam of one retains the highest-scoring child. The initial band is
centered on $P_0$ with half-width $b_0=0.0125/P_0$, corresponding to $\pm1.25\%$ in
frequency and therefore excluding $P_0/2$ and $2P_0$. We repeat this contraction for
eight rungs, each time evaluating the observable at the selected frequency; the final
estimate is $1/f$. Thus the learned ladder uses only eight observable evaluations per
series.

\paragraph{Training.}
The contraction network was trained once, before the first-stage model in this paper, on
59{,}520 training and 3{,}000 validation series from an earlier synthetic corpus generated
with the same replay of real sampling patterns and noise. Each series starts from a
period estimate produced by an earlier first-stage model; we retain only cases within
10\% of the true period, ensuring that the truth lies inside the initial band. At each
rung, for every hypothesis whose band contains the truth, we minimize the negative
log-likelihood of
\begin{equation}
x_{\mathrm{true}}=\frac{f_{\mathrm{true}}-f}{b}
\end{equation}
under the predicted Gaussian mixture, together with $0.3$ times the binary
cross-entropy for the band-containment probability $p$ over all hypotheses. The loss at
rung $r\in\{0,\ldots,7\}$ is weighted by $0.8^{7-r}$, giving later contractions greater
weight, and gradients are detached between rungs. During training only, if the selected
child leaves the true period outside its band while another proposed child still contains
it, that child is retained for the next rung. We optimize with AdamW \citep{Loshchilov2019} (learning rate
$3\times10^{-4}$, weight decay $0.01$), batch size 96, 5\% warm-up, gradient clipping at
1.0, and 25 epochs; epoch 16 is selected on validation. The network is not retrained on
the corpus of Section~\ref{sec:data}.

\paragraph{Band width.}
The initial half-width is the only second-stage hyperparameter selected using first-stage
outputs. We evaluated $b_0/P_0\in\{0.005,0.0075,0.01,0.0125,0.015,0.02\}$ on a random
80\% of the synthetic test split (48{,}182 series), using the seed-42 first-stage
estimates. We selected the value with the lowest median relative period error after
refinement among the 43{,}464 series whose first-stage estimate was within 10\% of the
true period. The six choices give median errors from $5.89\times10^{-6}$ to
$6.67\times10^{-6}$, with $0.0125$ giving the smallest error.

\paragraph{Gauss--Newton polish.}
For a fixed frequency $\nu$, we fit a $K$-harmonic Fourier model with a constant term to
all observations by weighted least squares, using weights $1/e_i^2$ normalized to mean
one. At fixed $\nu$, the Fourier amplitudes and the weighted residual sum $\chi^2(\nu)$
are available in closed form. Because the amplitudes minimize $\chi^2$ at fixed $\nu$,
its derivative with respect to frequency, holding the fitted amplitudes fixed, is
\begin{equation}
\frac{d\chi^2}{d\nu}
=
-2\sum_i w_i r_i\,\partial_\nu \hat m_i .
\end{equation}
We then take the Gauss--Newton step \citep{Nocedal2006}
\begin{equation}
\label{eq:gn-step}
\Delta\nu
=
-\frac{d\chi^2/d\nu}
{2\sum_i w_i(\partial_\nu\hat m_i)^2},
\qquad
|\Delta\nu|\le 2\times10^{-3}\nu ,
\end{equation}
and accept the step only if $\chi^2$ does not increase. We use $K=8$ and 30 steps,
starting from the ladder output. On the synthetic test split, the median
$|\Delta\log_{10}P|$ after the polish for seed 42 is $1.66$, $1.27$, $1.20$, $1.19$,
$1.21$, $1.24$ and $1.29\times10^{-6}$ for $K=2$, $4$, $6$, $8$, $12$, $16$ and $20$;
the full step-wise results are given in Table~\ref{tab:precision}. No trial frequencies
are enumerated.

\paragraph{Classical local refinement as a control.}
To isolate the contribution of the learned contraction, we replace it with a local
two-term periodogram \citep{VanderPlas2018}, using per-observation uncertainties,
restricted to the same initial band around the first-stage estimate. The periodogram
evaluates 2{,}049 frequencies across the band, then twice 2{,}049 frequencies across
$\pm4$ steps of the previous maximum, and a parabolic fit to the final peak gives the
local estimate (6{,}147 evaluations per series). On the synthetic test split, this
classical refinement reaches a median $|\Delta\log_{10}P|$ of $1.57\times10^{-6}$
(seed 42), below the $2.46\times10^{-6}$ of the learned ladder, while the ladder is
closer to the true period on $36.6\%$ $[36.2, 37.0]$ of series. We then apply the same
Gauss--Newton polish to both estimates, so the comparison isolates how the two methods
locate the frequency within the initial band. After polishing, the medians are
$1.11\times10^{-6}$ for the classical refinement and $1.19\times10^{-6}$ for the learned
ladder, and the polished ladder is the closer of the two on $51.1\%$ $[50.7, 51.5]$ of
series. For seeds 43 and 44 the corresponding shares are $36.7\%$ and $51.2\%$; the
medians are in Table~\ref{tab:precision}. The periodogram zoom moves $0.25\%$ to
$0.31\%$ of these series, depending on the seed, to a different multiple. The learned
ladder evaluates 8 frequencies per series, compared with 6{,}147 for the classical zoom.

\begin{table}[ht]
\caption{Precision of the second stage on the synthetic test split. Entries are the median
$|\Delta\log_{10}P|$ after each contraction rung, evaluated on series whose ladder output
is within $0.01$ in $\log_{10}P$ of the true period ($n$ per seed in the last row). The
half-width column gives the median band passed to the next rung, and ``truth in band''
gives the fraction of these series for which the true frequency remains inside that band
(both for seed 42). The classical local periodogram starts from the same first-stage
estimate and initial band. All three seeds are shown; the Gauss--Newton rows give the
final polished estimates.}
\label{tab:precision}
\centering
\small
\resizebox{\linewidth}{!}{\begin{tabular}{lccc@{\hspace{8pt}}cc}
\toprule
 & \multicolumn{3}{c}{median $|\Delta\log_{10}P|$} & half-width & truth in \\
\cmidrule(lr){2-4}
 & seed 42 & seed 43 & seed 44 & (dex, s42) & band (s42, \%) \\
\midrule
First-stage estimate & $7.10\times10^{-4}$ & $8.83\times10^{-4}$ & $5.73\times10^{-4}$ & $5.40\times10^{-3}$ & 99.0 \\
after rung 1 & $2.73\times10^{-5}$ & $3.02\times10^{-5}$ & $2.45\times10^{-5}$ & $1.41\times10^{-4}$ & 96.8 \\
after rung 2 & $3.05\times10^{-6}$ & $3.14\times10^{-6}$ & $3.02\times10^{-6}$ & $1.25\times10^{-5}$ & 94.0 \\
after rung 3 & $2.50\times10^{-6}$ & $2.50\times10^{-6}$ & $2.49\times10^{-6}$ & $9.43\times10^{-6}$ & 92.9 \\
after rung 4 & $2.46\times10^{-6}$ & $2.47\times10^{-6}$ & $2.45\times10^{-6}$ & $8.99\times10^{-6}$ & 92.6 \\
after rung 5 & $2.46\times10^{-6}$ & $2.47\times10^{-6}$ & $2.45\times10^{-6}$ & $8.85\times10^{-6}$ & 92.5 \\
after rung 6 & $2.46\times10^{-6}$ & $2.47\times10^{-6}$ & $2.45\times10^{-6}$ & $8.80\times10^{-6}$ & 92.5 \\
after rung 7 & $2.46\times10^{-6}$ & $2.47\times10^{-6}$ & $2.45\times10^{-6}$ & $8.77\times10^{-6}$ & 92.4 \\
after rung 8 & $2.46\times10^{-6}$ & $2.48\times10^{-6}$ & $2.46\times10^{-6}$ & $8.75\times10^{-6}$ & 92.4 \\
\midrule
+ Gauss--Newton polish & $1.19\times10^{-6}$ & $1.19\times10^{-6}$ & $1.18\times10^{-6}$ & & \\
\midrule
Local periodogram zoom & $1.57\times10^{-6}$ & $1.57\times10^{-6}$ & $1.57\times10^{-6}$ & & \\
\quad + Gauss--Newton polish & $1.11\times10^{-6}$ & $1.12\times10^{-6}$ & $1.11\times10^{-6}$ & & \\
\midrule
$n$ (same harmonic) & 53{,}299 & 53{,}222 & 53{,}263 & & \\
\bottomrule
\end{tabular}
}
\end{table}

\paragraph{What the ladder does.}
The learned contraction reduces the median error by more than an order of magnitude in
the first three rungs, from $7.10\times10^{-4}$ to $3.05\times10^{-6}$ for seed 42, and
then continues to tighten the band until the estimate stabilizes at approximately
$2.46\times10^{-6}$. The probability that the true frequency remains inside the retained
band falls from $99.0\%$ initially to $92.4\%$ after eight rungs, while the median band
width contracts from $5.40\times10^{-3}$ to $8.75\times10^{-6}$. Thus the ladder trades a
small amount of coverage for a progressively narrower local search region.
On the 17{,}129 held-out real series, starting the polish directly from the first-stage estimate leaves 800, 701 and 945 series at $\theta<0.4$ for seeds 42, 43 and 44, against 11{,}600, 11{,}571 and 11{,}596 after the full second stage. The full second stage gives the tighter fold on 16{,}300, 16{,}413 and 16{,}200 series and the looser fold on 664, 568 and 700. The accumulated phase drift in Section~\ref{sec:results} is measured relative to the published period over the full record, on the held-out series where LagFormer and the published period choose the same multiple (13{,}814 for seed 42). Its median is 10.3, 12.7 and 8.7 cycles after the first stage for seeds 42, 43 and 44, and 0.007 cycles after the second stage for all three, with 97.4\%, 96.9\% and 97.5\% of series within 0.2 cycles.

\paragraph{Learned versus classical local refinement.}
After the same Gauss--Newton polish, the learned ladder and the local periodogram reach median errors of $1.19\times10^{-6}$ and $1.11\times10^{-6}$, and the polished ladder is the closer of the two on 51.1\% of series. The ladder reaches this precision without scanning the band. It reads the phase advance across chunks and moves directly toward the frequency, while the periodogram evaluates the band on a grid. Because the initial band excludes $P_0/2$ and $2P_0$, the ladder never changes the selected harmonic, whereas the periodogram zoom moves 0.25\% to 0.31\% of series to a different multiple. The second stage therefore keeps the grid-free design of the first stage and leaves every choice of multiple to it.

\section{Error Breakdown}
\label{app:errors}

This section reports $\mathrm{Acc}_{20}$, the fraction with $|\hat{P}/P-1|$ below 0.2, the gross-error rate, the fraction with $|\log_{10}(\hat{P}/P)|>0.5$, and the harmonic structure
of first-stage errors, supporting Sections~\ref{sec:intro} and~\ref{sec:results}.

We count an estimate as an error when $\bigl|\hat P/P-1\bigr|\ge0.1$, and assign each
error to ratio $r$ when $\bigl|\hat P/(rP)-1\bigr|<0.1$. Table~\ref{tab:ratios} shows the
resulting error structure. On synthetic series, $80.7\%$ of the periodogram's errors
occur at half the true period, compared with $33.8\%$ for LagFormer. On real series, the
same pattern is even stronger for the searches: $86.9\%$ of periodogram errors occur at
half the catalogue period, compared with $31.6\%$ for LagFormer. LagFormer's most common
real-data error is instead twice the catalogue period, accounting for $45.5\%$ of its
errors, a disagreement the data often settle in LagFormer's favour. On 536 of the 1{,}466 held-out series where LagFormer reports twice the catalogue period, the label-free test of Appendix~\ref{app:fp} shows that the catalogue period is too short (Table~\ref{tab:factor2}). The raw-value correlogram network ($C=1$) shows a similar harmonic structure,
with errors concentrated at simple multiples on both datasets. Gross errors remain
uncommon for all estimators; on real series, the periodogram and LagFormer have nearly
identical rates of $1.44\%$ and $1.45\%$.

\begin{table}[ht]
\caption{First-stage $\mathrm{Acc}_{20}$ (\%), gross errors ($|\log_{10}(\hat P/P)|>0.5$, \%
of all series), number of errors ($|\hat P/P-1|\ge0.1$), and share of errors (\%) at each
ratio $\hat P/P$ within 10\%. Synthetic: test split, $n=60{,}227$; real: held-out set,
$n=17{,}129$, against the catalogue period. LagFormer is the mean over three seeds and the
$C=1$ network is seed 42, as in Table~\ref{tab:main}.}
\label{tab:ratios}
\centering
\footnotesize
\setlength{\tabcolsep}{3pt}
\resizebox{\linewidth}{!}{\begin{tabular}{lccccc@{\hspace{8pt}}ccccc}
\toprule
 & \multicolumn{5}{c}{Synthetic} & \multicolumn{5}{c}{Real} \\
\cmidrule(lr){2-6}\cmidrule(lr){7-11}
 & Periodogram & PDM & CE & $C{=}1$ & LagFormer & Periodogram & PDM & CE & $C{=}1$ & LagFormer \\
\midrule
Acc$_{20}$ & 69.45 & 85.23 & 82.44 & 90.09 & 90.86 & 72.57 & 83.00 & 80.79 & 81.71 & 81.41 \\
Gross errors & 2.28 & 2.00 & 3.35 & 1.07 & 1.10 & 1.44 & 1.07 & 1.47 & 1.35 & 1.45 \\
Errors ($n$) & 18{,}510 & 9{,}009 & 10{,}742 & 6{,}319 & 5{,}919 & 4{,}748 & 2{,}955 & 3{,}338 & 3{,}255 & 3{,}316 \\
\midrule
$\hat P/P = 1/2$ & 80.7 & 59.4 & 56.8 & 35.0 & 33.8 & 86.9 & 76.3 & 71.4 & 35.8 & 31.6 \\
$\hat P/P = 2$ & 0.6 & 8.7 & 5.9 & 14.4 & 11.8 & 0.2 & 7.1 & 9.6 & 41.5 & 45.5 \\
$\hat P/P = 1/3$ & 6.1 & 9.4 & 8.0 & 11.6 & 12.8 & 3.6 & 4.7 & 4.3 & 3.4 & 3.4 \\
$\hat P/P = 3$ & 0.4 & 1.2 & 1.7 & 1.6 & 1.7 & 0.3 & 0.4 & 0.8 & 0.9 & 1.2 \\
Other & 12.2 & 21.3 & 27.6 & 37.4 & 40.0 & 8.9 & 11.5 & 13.8 & 18.5 & 18.3 \\
\bottomrule
\end{tabular}
}
\end{table}

\section{Retrained Learned Estimators}
\label{app:learned}

This section describes how the published learned estimators of Table~\ref{tab:main}
were retrained on our corpus. All use the template-disjoint split of
Section~\ref{sec:data}, are selected on its validation part, and are scored on the same
test and held-out series as LagFormer.

\paragraph{Windowed-periodogram CNN.} The direct regressor of
\citet{Claytor2022} and \citet{Schochet2025} reads an image of periodogram power against
time. For each series we compute the weighted Lomb--Scargle power of the reference
implementation at 128 time centres and 128 periods, each observation's weight tapered by a
Gaussian window of width $2/\nu$ around the centre, average-pool the image to
$64\times64$ and scale it to 8 bits per image. The convolutional network and its Laplace
negative log-likelihood are used unchanged. Three changes follow from the task: the
period axis spans 0.025 to 125 time units on a logarithmic scale instead of 1 to 30 on a
linear one, the target is $(\log_{10}P+2)/4.08$ so that it covers LagFormer's output
range, and cells with fewer than two effective observations are set to zero instead of
being interpolated. Training follows the published recipe: Adam \citep{Kingma2015}, the learning rate
reduced by a factor 0.7 after 3 epochs without improvement in validation loss, batch 100,
and early stopping after 20 such epochs. Four variants completed: channel widths
$(8,16,32)$ and $(64,128,256)$ at the published initial learning rate $10^{-5}$, and
$(32,64,128)$ at $10^{-4}$ and $10^{-3}$. We report the one with the lowest validation
loss, widths $(32,64,128)$ at $10^{-4}$, stopped at epoch 64 with its best weights from epoch
44. It reaches validation $\mathrm{Acc}_{10}$ of 26.06\%, test $\mathrm{Acc}_{10}$ of
25.72\% and held-out $\mathrm{Agr}_{10}$ of 20.82\%. The variant at $10^{-3}$ has a
higher validation $\mathrm{Acc}_{10}$ (27.19\%) and a higher validation loss.

\paragraph{Irregular-sampling encoder.} This row uses the encoder of
Section~\ref{sec:enc}, whose time encoding and block structure follow
\citet{DonosoOliva2023}, with the layer pooling of Section~\ref{sec:pool} and a
three-layer MLP ($384\to256\to128\to512$) in place of the correlogram, comb and decoder.
It is trained with LagFormer's output distribution, loss, sampling and schedule
(Tables~\ref{tab:hparams}--\ref{tab:hparams-opt}), and $\tau$ is chosen on validation in the same way. Its
validation $\mathrm{Acc}_{10}$ is between 15.77\% and 15.98\% at every evaluation from
epoch 2 to epoch 8, and its final validation loss, 5.33, is close to 5.53, the loss of
predicting the training label distribution for every series. The same encoder that drives LagFormer therefore cannot read the period through a pooled readout. Pooling the observations into one vector discards the time differences between them, which carry the period, whereas LagFormer's correlogram correlates the encoder's features across lags and keeps them. This row thus isolates the lag-domain readout as what turns the encoder's features into a period.
It reaches test $\mathrm{Acc}_{10}$ of 16.43\% and held-out $\mathrm{Agr}_{10}$ of 17.98\%.

\paragraph{FAN encoder.} This row is the same pooled-encoder architecture as the
irregular-sampling encoder above, except that each feed-forward block replaces its two
linear layers with gated Fourier Analysis Network (FAN) layers following
\citet{Dong2024}, using the authors' Transformer time-series setting in which both
projections are gated FAN layers with dropout between them and no intermediate
activation. The rest of the model, the training schedule and the choice of $\tau$ are
unchanged, so the comparison isolates whether a periodicity-oriented FFN improves a
direct readout from the encoder. Validation $\mathrm{Acc}_{10}$ rises only from
14.99\% at epoch 2 to 16.21\% at epoch 8, and the final validation loss is 5.27, again
near the label-distribution floor of 5.53. On the reported splits it reaches test
$\mathrm{Acc}_{10}$ of 17.07\% and held-out $\mathrm{Agr}_{10}$ of 19.25\%, slightly
above the MLP feed-forward encoder and still far below LagFormer and every classical
search. A periodicity-oriented feed-forward block therefore does not replace the lag-domain readout. Periodic activations act on each observation's features, not on the time differences between observations, so they cannot expose a period that, in sparse series, only the lags between observations reveal.

\section{Fold Quality}
\label{app:fold}

This section supports the fold-quality paragraph of Section~\ref{sec:results}. Fold quality is $\theta$ with 18 phase bins averaged over 80 shifts of the bin edges, at the catalogue period as published and at LagFormer's period after the second stage, on all 17{,}129 held-out series. Where they choose the same multiple as the catalogue, seeds 43 and 44 fold more tightly than the catalogue period on 7{,}166 and 7{,}172 series and less tightly on 6{,}611 and 6{,}563, against 7{,}167 and 6{,}588 for seed 42; they have 11{,}571 and 11{,}596 series at $\theta<0.4$, against 11{,}600 for seed 42.

The second stage runs on every series and moves the period only within the band around
the first-stage estimate, so it cannot change which multiple was chosen.
Table~\ref{tab:fullpipeline} confirms this on the synthetic test split, where accuracy is
unchanged and only $\mathrm{MAE}_{\log}$ falls. The same holds for the periodogram, whose accuracy stays at 69.3\% after the second stage, so the second stage cannot repair a wrong choice of multiple and LagFormer's accuracy advantage comes entirely from its first stage.

\begin{table}[ht]
\caption{First-stage and full two-stage estimates on the synthetic test split
($n=60{,}227$). LagFormer is the mean over three seeds. The periodogram row passes the
periodogram's period through the same second stage.}
\label{tab:fullpipeline}
\centering
\small
\begin{tabular}{lccc}
\toprule
 & Acc$_{10}$ & Acc$_{20}$ & MAE$_{\log}$ \\
\midrule
LagFormer, first stage only & 90.17 & 90.86 & 0.0360 \\
LagFormer, full & 90.17 & 90.86 & 0.0353 \\
\midrule
Periodogram, first stage only & 69.27 & 69.45 & 0.1093 \\
Periodogram, full & 69.26 & 69.45 & 0.1093 \\
\bottomrule
\end{tabular}

\end{table}

\section{Label Source, False Positives, Independent Periods, Stress and Cost}
\label{app:fp}
{
\paragraph{Label source.} The catalogue periods of the real series come from the nested ELS\_ECE\_EAOV procedure \citep{Healy2024}, which keeps the 50 strongest Lomb--Scargle and conditional-entropy peaks and returns the one with the highest analysis-of-variance significance. Table~\ref{tab:labelsource} scores the same synthetic predictions against the true period and against labels produced by each classical search on the same series. Each search agrees most with labels from its own family, and PDM and CE agree with each other on 90.3\%. Against the true period LagFormer leads PDM by 5.1 points; against CE labels PDM leads by 7.6. On real series, whose catalogue period is the optimum of an AoV search (Section~\ref{sec:data}), PDM leads LagFormer by 2.1 points.

\begin{table}[ht]
\caption{Synthetic test split ($n=60{,}227$): Acc$_{10}$ against the true period and against the period returned by each search. AoV and PDM share their optimum at equal bins.}
\label{tab:labelsource}
\centering\small
\begin{tabular}{lcccc}
\toprule
 & True period & LS label & CE label & PDM label \\
\midrule
Periodogram (LS) & 69.27 & (100) & 78.20 & 78.25 \\
PDM & 85.04 & 78.25 & 90.29 & (100) \\
CE & 82.16 & 78.18 & (100) & 90.29 \\
ACF-input network ($C=1$) & 89.51 & 70.89 & 82.33 & 85.09 \\
LagFormer (3 seeds) & \textbf{90.18} & 70.86 & 82.66 & 85.41 \\
\bottomrule
\end{tabular}
\end{table}

\paragraph{Odd-harmonic test.} For a period $P$ we fit, by least squares, a Fourier series in $2\pi t/2P$ with a constant and harmonics 1 to 12, and a reduced model with the constant and the even harmonics only, which are exactly the harmonics of $1/P$. An $F$-test on the twelve odd-harmonic coefficients asks whether the two halves of the fold at $2P$ differ, in which case the series does not repeat at $P$ and $P$ is too short. Red noise and non-Gaussian errors break the nominal $F$ distribution: on 4{,}000 synthetic test series tested at twice their true period, where the odd terms are absent by construction, $p<0.01$ fires on 21.5\%. We therefore use the 1\% quantile of these null $p$-values, $5.1\times10^{-32}$, as the threshold. At the true period the test then fires on 87.3\% of series, from 56\% for unclassified variables to 100\% for RRab series. The mirror test applies the same test at $P$ itself: significant odd harmonics of $1/P$ show that the series does not repeat at $P/2$, so $P$ is not a doubled period. Counts are therefore conservative, and about 1\% of each method's flags may be false alarms.

\begin{table}[ht]
\caption{Factor-two disagreements on the 17{,}129 held-out series (periods within 2\%), and the number on which the data require the longer period, so that the shorter one is wrong.}
\label{tab:factor2}
\centering\small
\begin{tabular}{lrrl}
\toprule
Disagreement & $n$ & Longer period required & Shorter period wrong for \\
\midrule
LagFormer $= 2\times$ PDM & 2{,}553 & 1{,}291 & PDM \\
PDM $= 2\times$ LagFormer & 113 & 31 & LagFormer \\
PDM $=$ catalogue$/2$ & 2{,}250 & 1{,}008 & PDM \\
LagFormer $=$ catalogue$/2$ & 1{,}023 & 154 & LagFormer \\
LagFormer $= 2\times$ catalogue & 1{,}466 & 536 & catalogue \\
\bottomrule
\end{tabular}
\end{table}

Table~\ref{tab:symmetric} applies the test to the catalogue period as published, to LagFormer's and $C=1$'s periods after the second stage, and to PDM's period from its own grid, on every held-out series. Where LagFormer reports twice PDM's period, the data require the longer period on 1{,}291 series; where PDM reports twice LagFormer's, on 31 of 113.

\begin{table}[ht]
\caption{Label-free test of each estimator's period on the 17{,}129 held-out series: the catalogue period as published, LagFormer and $C=1$ after the second stage, PDM at its own grid period. Too short: the data require $2P$.}
\label{tab:symmetric}
\centering\footnotesize
\setlength{\tabcolsep}{3.5pt}
\begin{tabular}{lrrrr}
\toprule
 & Catalogue & LagFormer & $C=1$ & PDM \\
\midrule
Too short & 1{,}553 & \textbf{1{,}154} & 1{,}345 & 2{,}228 \\
\quad of which $\theta<0.4$ & 1{,}431 & 1{,}098 & 1{,}274 & 1{,}957 \\
$\theta<0.4$ & 11{,}866 & 11{,}600 & 11{,}544 & 11{,}540 \\
$\theta<0.4$, not too short & 10{,}435 & \textbf{10{,}502} & 10{,}270 & 9{,}583 \\
\bottomrule
\end{tabular}
\end{table}

The test cannot prove a period too long. Requiring in addition significant odd harmonics at $P$ itself leaves 9{,}783 series at $\theta<0.4$ for LagFormer, 9{,}786 for the catalogue period and 9{,}575 for PDM.

\paragraph{False positives on synthetic series.} Table~\ref{tab:synthfp} scores each estimator's final period on the synthetic test split, where the period is known. A wrong period ($|\hat P/P-1|\ge0.1$) that reaches a fold cut is a false positive. Passing PDM's periods through our second stage leaves its wrong share at 9.6\%, so LagFormer's lower false-positive rate comes from choosing the right period, not from refinement.

\begin{table}[ht]
\caption{Synthetic test split ($n=60{,}227$), $\theta$ at 18 bins and 80 shifts at each estimator's final period. The true period reaches $\theta<0.4$ on 42{,}199 series.}
\label{tab:synthfp}
\centering\small
\begin{tabular}{lrrr}
\toprule
 & PDM & PDM, refined & LagFormer \\
\midrule
Wrong periods & 9{,}009 & 9{,}009 & 5{,}900 \\
\quad folding more tightly than the true period & 3{,}450 & 3{,}953 & 2{,}012 \\
\quad with $\theta<0.4$ & 3{,}892 & 4{,}056 & \textbf{1{,}441} \\
\quad with $\theta\le0.7$ & 7{,}065 & 7{,}120 & 3{,}098 \\
Correct periods with $\theta<0.4$ & 37{,}113 & 38{,}286 & \textbf{39{,}858} \\
Wrong share of periods with $\theta<0.4$ & 9.5\% & 9.6\% & \textbf{3.5\%} \\
Wrong share of periods with $\theta\le0.7$ & 12.8\% & 12.9\% & \textbf{5.9\%} \\
\bottomrule
\end{tabular}
\end{table}

\paragraph{Learned channels under stress.} Table~\ref{tab:stress} scores the full model ($C=24$) and the ACF-input network ($C=1$), three seeds each, on 6{,}601 synthetic test series drawn with the class shares of the 17{,}129 real held-out series (46\% contact binaries) and disjoint from the other test subsets. For each perturbation it gives Acc$_{10}$ averaged over seeds and the exact paired counts: series only $C=24$ gets right and series only $C=1$ gets right (mean over seeds). Outliers shift a random fraction of values by $5+|t_3|$ robust standard deviations in a random direction. Real-amplitude outliers instead draw the shift from the residual outliers of 5{,}000 real held-out series (median 2.9 robust standard deviations, 68\% on the faint side; 99\% of real series have fewer than 4.1\% such points). Zero-point offsets shift every point of a random fraction of nights by one such draw. The lower block uses 10{,}010 family-balanced test series and two seeds per arm; noise $\times k$ adds Gaussian noise so that the total is $k$ times the reported error, cropping keeps the first fraction of the baseline, and thinning keeps a random fraction of nights.

\begin{table}[ht]
\caption{Acc$_{10}$ under controlled perturbations, with the exact paired counts of series only one arm gets right.}
\label{tab:stress}
\centering\small
\begin{tabular}{lcccc}
\toprule
Perturbation & $C=24$ & $C=1$ & $\Delta$ & only $C=24$ / only $C=1$ \\
\midrule
\multicolumn{5}{l}{\emph{Real class mix, 6{,}601 series, three seeds}} \\
None & 88.72 & 88.23 & $+0.49$ & 229 / 197 \\
2\% outliers & 80.80 & 77.42 & $+3.38$ & 541 / 318 \\
5\% outliers & 70.85 & 64.74 & $+6.11$ & 842 / 439 \\
10\% outliers & 56.25 & 47.01 & $+9.24$ & 1{,}074 / 465 \\
10\% real-amplitude outliers & 72.50 & 67.91 & $+4.60$ & 744 / 440 \\
10\% of nights with zero-point offsets & 64.33 & 60.27 & $+4.05$ & 756 / 488 \\
50\% of nights and 10\% outliers & 37.15 & 31.35 & $+5.80$ & 905 / 523 \\
\midrule
\multicolumn{5}{l}{\emph{Family-balanced, 10{,}010 series, two seeds}} \\
None & 90.19 & 89.28 & $+0.91$ & 311 / 219 \\
Noise $\times2$ & 84.46 & 83.24 & $+1.22$ & 445 / 323 \\
Noise $\times3$ & 77.69 & 76.31 & $+1.38$ & 570 / 432 \\
Baseline $/4$ & 78.94 & 78.36 & $+0.58$ & 499 / 441 \\
Baseline $/16$ & 55.31 & 53.75 & $+1.56$ & 870 / 713 \\
50\% of nights & 81.32 & 80.77 & $+0.55$ & 484 / 428 \\
12.5\% of nights & 35.25 & 35.15 & $+0.10$ & 921 / 911 \\
\bottomrule
\end{tabular}
\end{table}

\paragraph{Choice of multiple.} Table~\ref{tab:harmsel} reports how often each method chooses the right member of the harmonic family ($P/2$, $P$ or $2P$) when its estimate lies in that family, with the resulting error counts.

\begin{table}[ht]
\caption{Synthetic test split: right member of the harmonic family, error counts, and Acc$_{10}$ on eclipsing binaries.}
\label{tab:harmsel}
\centering\footnotesize
\setlength{\tabcolsep}{3.5pt}
\begin{tabular}{lrrrrrr}
\toprule
 & Acc$_{10}$ & Right member & $P/2$ errors & $2P$ errors & EB & EA \\
\midrule
Periodogram & 69.27 & 73.5\% & 14{,}942 & 106 & 6.3 & 39.2 \\
PDM & 85.04 & 89.3\% & 5{,}348 & 782 & 80.5 & 77.1 \\
CE & 82.16 & 88.0\% & 6{,}101 & 629 & 64.9 & 75.4 \\
LagFormer (seed 42) & \textbf{90.20} & \textbf{95.3\%} & \textbf{2{,}030} & 660 & \textbf{96.5} & \textbf{92.2} \\
\bottomrule
\end{tabular}
\end{table}

\paragraph{What more multiples add.} On the 53{,}187 synthetic test series that both get within 10\%, $K=218$ is more precise than $K=54$: median relative error $0.165\%$ against $0.205\%$, a ratio of $0.81$ $[0.80, 0.81]$, with $K=160$ at $0.168\%$. Acc$_{10}$ does not count this, as its errors are categorical ($P/2$ and daily aliases) and similar across $K$. Higher multiples cannot resolve either, because a shape with near-equal halves is equally ambiguous between $P$ and $P/2$ at every multiple, and $f$ and $f\pm1$\,d$^{-1}$ differ only in the fraction of a day of each lag, which wide high-$k$ bins average out. A log-lag bin spans a fixed fraction $\delta=\Delta_{\mathrm{lag}}\ln 10\approx0.0046$ of its lag, so the bin holding the $k$-th multiple spans $k\delta$ periods and scales the tooth's contrast by $\mathrm{sinc}(k\delta)$: $0.90$ at $k=54$, $0.32$ at $k=160$, and zero at $K=218=\lceil1/\delta\rceil$, the largest $K$ whose teeth fall in distinct bins. $K=218$ is therefore the largest comb whose teeth remain distinct, and it uses every multiple that still adds contrast, which makes its correct estimates 19\% more precise than those of $K=54$ and gives the second stage a closer starting point. Widening the lag bins at fixed $K=54$ lowers the contrast of the low multiples too, to $0.64$ at $k=54$ for bins $2\times$ wider and to zero when the lag grid equals the period grid, and Acc$_{10}$ falls with it (Table~\ref{tab:ablations}).

\paragraph{Cost of $K$ and of the lag grid.} Table~\ref{tab:kcost} times each module on an A6000 GPU (bf16, batch 8, median of 40 forward passes, per series). The comb's time and parameters are linear in $K$, and the correlogram's time is linear in the number of lag bins; the encoder dominates the total.

\begin{table}[ht]
\caption{Per-series forward time and parameters. Accuracy of each setting is in Table~\ref{tab:ablations}. The two right columns come from a separate timing run, in which the 2{,}920-bin $K=54$ model takes 7.50\,ms in total.}
\label{tab:kcost}
\centering\small
\begin{tabular}{lrrrrrr}
\toprule
 & \multicolumn{4}{c}{Lag bins 2{,}920} & \multicolumn{2}{c}{$K=54$} \\
\cmidrule(lr){2-5}\cmidrule(lr){6-7}
 & $K=218$ & $K=160$ & $K=96$ & $K=54$ & 1{,}461 bins & 731 bins \\
\midrule
Comb (ms) & 0.66 & 0.48 & 0.31 & 0.18 & 0.17 & 0.17 \\
Correlogram (ms) & 0.98 & 0.95 & 0.92 & 0.89 & 0.53 & 0.34 \\
Full forward (ms) & 8.58 & 8.36 & 8.16 & 7.89 & 7.10 & 7.00 \\
Comb parameters & 1.81M & 1.33M & 0.80M & 0.46M & 0.46M & 0.46M \\
\bottomrule
\end{tabular}
\end{table}

\paragraph{Periods measured by other surveys.} Agreement with the catalogue cannot measure accuracy, because the catalogue period is chosen by AoV, which shares its optimum with PDM. Table~\ref{tab:indep} therefore scores every method of Table~\ref{tab:main}, unchanged and without retraining, against periods measured by other surveys on the same series. Catalina: 44{,}890 vetted variables of \citet{Drake2014}, periods from Catalina Sky Survey photometry. Gaia DR3 \citep{GaiaDR3,Eyer2023}: RR Lyrae and Cepheid periods (fundamental or first overtone) and eclipsing-binary orbital periods from Gaia photometry, joined to the series by Pan-STARRS1 identifier (Gaia's best-neighbour table), at most 2{,}500 series per type, 6{,}776 in all. The last columns give the exact paired counts against LagFormer.

\begin{table}[ht]
\caption{Acc$_{10}$ against independently measured periods on the same series. Paired counts: series only LagFormer gets right / series only the row's method gets right (mean over seeds for LagFormer).}
\label{tab:indep}
\centering\footnotesize
\setlength{\tabcolsep}{3.5pt}
\begin{tabular}{lrrrr}
\toprule
 & \multicolumn{2}{c}{Catalina (44{,}890)} & \multicolumn{2}{c}{Gaia DR3 (6{,}776)} \\
\cmidrule(lr){2-3}\cmidrule(lr){4-5}
 & Acc$_{10}$ & only LF / only row & Acc$_{10}$ & only LF / only row \\
\midrule
LagFormer (3 seeds) & \textbf{41.49} & -- & \textbf{69.91} & -- \\
ACF-input network ($C=1$, 3 seeds) & 39.75 & 1{,}962 / 1{,}180 & 69.20 & 194 / 146 \\
PDM & 28.36 & 6{,}977 / 1{,}080 & 64.45 & 559 / 189 \\
AoV & 28.18 & 7{,}040 / 1{,}065 & 64.42 & 560 / 188 \\
CE & 27.69 & 7{,}409 / 1{,}212 & 64.82 & 551 / 206 \\
Periodogram & 19.58 & 10{,}699 / 861 & 60.92 & 802 / 193 \\
Windowed-periodogram CNN & 11.97 & 15{,}282 / 2{,}029 & 30.58 & 2{,}796 / 131 \\
Irregular-sampling encoder & 16.66 & 14{,}370 / 3{,}223 & 28.26 & 2{,}977 / 155 \\
FAN encoder & 15.62 & 14{,}489 / 2{,}876 & 30.71 & 2{,}830 / 174 \\
\bottomrule
\end{tabular}
\end{table}

By type, LagFormer and PDM reach 26.5 and 9.7 on Catalina contact binaries, 58.1 and 34.4 on detached binaries, and 86.3 and 85.5 on RRab series; on Gaia eclipsing binaries 32.0 and 17.2, and on RRab 96.4 and 94.0. Most of the remaining contact-binary misses are at half the orbital period (60\% of LagFormer's answers, 80\% of PDM's). Where Catalina and the ZTF catalogue overlap (1{,}128 series), the catalogue matches the Catalina period on 31.8\% and LagFormer on 42.2\%, so the model is not reproducing the catalogue it was compared with.

\paragraph{Low absolute agreement and fold quality.} The Catalina and Gaia periods are themselves periodogram searches, on other observations, so we also judge them by fold quality on our series. Since $\theta$ is biased toward harmonics, we compare only series on which LagFormer and the published period choose the same multiple, 18{,}717 of 44{,}890 for Catalina and 4{,}719 of 6{,}776 for Gaia. After the second stage, LagFormer's period folds more tightly ($\theta$ at 18 bins and 80 shifts) than the published period on 16{,}340 (87.3\%) and 4{,}244 (89.9\%) of them. Over all series it reaches $\theta<0.4$ on 35{,}345 against 33{,}091 for Catalina and on 5{,}007 against 4{,}528 for Gaia. The low absolute Acc$_{10}$ on Catalina comes from contact binaries. They are 66\% of the sample (29{,}527 series) and are listed at the orbital period, twice the period at which the series repeats. On the 8{,}408 pulsating series every method reaches 84--90\%.

\paragraph{Cost per method.} Table~\ref{tab:methodcost} times each first-stage method alone on one RTX~6000 Ada GPU over the same 2{,}000 Gaia series (sustained wall time of the whole run, including start-up and data loading, divided by the number of series; LagFormer and $C=1$ are the median of five runs). The grid searches use the fused CUDA kernels behind Table~\ref{tab:main} on the paper's grid of about 1.1M trial frequencies; Lomb--Scargle is the exact floating-mean periodogram on the same grid, which returns the same peak as the astropy implementation on all 2{,}000 series. On CPU, astropy's fast Lomb--Scargle needs 17.5 core-seconds per series on these baselines.

\begin{table}[ht]
\caption{First-stage time per series on one GPU (RTX 6000 Ada, 2{,}000 Gaia series, each method alone, sustained wall time including start-up and loading; LagFormer and $C=1$ are the median of five runs).}
\label{tab:methodcost}
\centering\small
\begin{tabular}{lr}
\toprule
Method & ms per series \\
\midrule
LagFormer & 3.9 \\
ACF-input network ($C=1$) & 3.7 \\
Conditional entropy & 42.2 \\
PDM & 93.5 \\
AoV & 94.3 \\
Lomb--Scargle & 140 \\
\bottomrule
\end{tabular}
\end{table}
}

\section{Accuracy by Period, Sampling and Family}
\label{app:strata}

This section breaks the first-stage results of Table~\ref{tab:main} down by period, by
the number of observations and by waveform family, to show where LagFormer and the
periodogram each agree with the reference. Series with more than 1{,}536 observations are
windowed to 1{,}536 (Section~\ref{sec:norm}).

\paragraph{Period range.}
Table~\ref{tab:strata-period} shows accuracy across period ranges. On synthetic series,
LagFormer remains between 88.6\% and 91.7\% Acc$_{10}$ across all four ranges, while the
periodogram ranges from 63.3\% to 80.2\%, showing that LagFormer's advantage is not
confined to a particular period scale. On real series, the comparison depends strongly
on period: below 0.2 time units, the periodogram agrees with the catalogue on 98.6\% of
series versus 85.4\% for LagFormer. Above 0.2, LagFormer is ahead in every range, with
margins of 26.3, 35.1, and 11.2 points for $0.2\le P<1$, $1\le P<5$, and $P\ge5$,
respectively.

\begin{table}[H]
\caption{First-stage Acc$_{10}$ (synthetic) and Agr$_{10}$ (real), \%, by period range
(time units), for LagFormer (mean over three seeds) and the periodogram. Synthetic: test
split; real: held-out set.}
\label{tab:strata-period}
\label{tab:strata}
\centering
\small
\begin{tabular}{lrcc@{\hspace{10pt}}rcc}
\toprule
 & \multicolumn{3}{c}{Synthetic} & \multicolumn{3}{c}{Real} \\
\cmidrule(lr){2-4}\cmidrule(lr){5-7}
 & $n$ & LagFormer & Periodogram & $n$ & LagFormer & Periodogram \\
\midrule
$P<0.2$ & 13{,}329 & 88.6 & 78.1 & 8{,}005 & 85.4 & 98.6 \\
$0.2\le P<1$ & 33{,}577 & 91.1 & 66.5 & 7{,}089 & 76.2 & 49.9 \\
$1\le P<5$ & 10{,}119 & 88.8 & 63.3 & 1{,}662 & 78.8 & 43.7 \\
$P\ge5$ & 3{,}202 & 91.7 & 80.2 & 373 & 70.7 & 59.5 \\
\bottomrule
\end{tabular}

\end{table}

\paragraph{Number of observations.}
Table~\ref{tab:strata-n} shows the effect of sampling density. Both estimators generally
improve as more observations are available. On synthetic series, LagFormer rises from
73.5\% Acc$_{10}$ for fewer than 300 observations to 92.9\% for the 1{,}536-observation
window, while the periodogram rises from 63.5\% to 69.0\%. The real series show the same
overall trend, although LagFormer trails the periodogram in the sparsest bin: 48.4\%
versus 53.9\% agreement among the 369 series with fewer than 300 observations. Above 300
observations, LagFormer is ahead in every bin, reaching 81.9\% agreement for the
1{,}536-observation window.

\begin{table}[H]
\caption{First-stage Acc$_{10}$ (synthetic) and Agr$_{10}$ (real), \%, by number of
observations $n$, for LagFormer (mean over three seeds) and the periodogram. Synthetic:
test split; real: held-out set. Series with more than 1{,}536 observations are windowed
to 1{,}536.}
\label{tab:strata-n}
\centering
\small
\begin{tabular}{lrcc@{\hspace{10pt}}rcc}
\toprule
 & \multicolumn{3}{c}{Synthetic} & \multicolumn{3}{c}{Real} \\
\cmidrule(lr){2-4}\cmidrule(lr){5-7}
 & $n$ & LagFormer & Periodogram & $n$ & LagFormer & Periodogram \\
\midrule
$n<300$ & 3{,}690 & 73.5 & 63.5 & 369 & 48.4 & 53.9 \\
$300\le n<600$ & 14{,}804 & 87.8 & 68.4 & 1{,}628 & 76.4 & 70.4 \\
$600\le n<1000$ & 16{,}243 & 92.0 & 70.3 & 4{,}912 & 82.0 & 73.6 \\
$1000\le n<1536$ & 15{,}461 & 92.8 & 70.5 & 6{,}572 & 81.8 & 72.8 \\
$n=1536$ (window) & 10{,}029 & 92.9 & 69.0 & 3{,}648 & 81.9 & 72.2 \\
\bottomrule
\end{tabular}

\end{table}

\paragraph{Waveform family.}
Table~\ref{tab:strata-family} breaks the results down by source family. On real series,
much of LagFormer's advantage comes from eclipsing systems, where the periodogram
frequently returns half the catalogue period: LagFormer agrees on 83.8\% of EA series
versus 41.9\% for the periodogram, and on 94.1\% of EB series versus 18.9\%. On the
pulsating families RRAB, RRC, and DSCT, the two methods are much closer, differing by at
most 3.4 points, while EW is the main family where the periodogram remains ahead, 84.2\%
versus 82.3\%. The synthetic family results show a similar range of behavior: both
methods perform very well on families such as CEPH and RRAB, while the periodogram has
particularly low accuracy on EB and BIN\_UNTYPED. Overall, the family breakdown shows
that the real-data difference is concentrated in waveform classes where harmonic
selection is especially consequential.

\begin{table}[H]
\caption{First-stage Acc$_{10}$ (synthetic) and Agr$_{10}$ (real), \%, by waveform family,
for LagFormer (mean over three seeds) and the periodogram. Synthetic: test split; real:
held-out set. Family labels are those of the source catalogue; ``--'' marks cells with
fewer than 20 series.}
\label{tab:strata-family}
\centering
\small
\begin{tabular}{lrcc@{\hspace{10pt}}rcc}
\toprule
 & \multicolumn{3}{c}{Synthetic} & \multicolumn{3}{c}{Real} \\
\cmidrule(lr){2-4}\cmidrule(lr){5-7}
 & $n$ & LagFormer & Periodogram & $n$ & LagFormer & Periodogram \\
\midrule
ACCRETOR & 0 & -- & -- & 50 & 15.3 & 24.0 \\
BIN\_UNTYPED & 4{,}645 & 91.6 & 49.3 & 2{,}309 & 83.5 & 48.9 \\
CEPH & 4{,}734 & 98.9 & 96.0 & 33 & 87.9 & 87.9 \\
DSCT & 4{,}552 & 92.2 & 95.5 & 184 & 92.8 & 96.2 \\
EA & 4{,}593 & 91.7 & 39.2 & 332 & 83.8 & 41.9 \\
EB & 4{,}749 & 96.5 & 6.3 & 90 & 94.1 & 18.9 \\
ECL\_UNTYPED & 4{,}581 & 85.9 & 50.9 & 1{,}822 & 77.5 & 53.0 \\
EW & 4{,}600 & 92.1 & 78.4 & 7{,}857 & 82.3 & 84.2 \\
PNP\_UNTYPED & 4{,}672 & 79.6 & 66.4 & 3{,}436 & 75.4 & 71.8 \\
PULS\_UNTYPED & 4{,}678 & 84.6 & 81.9 & 252 & 79.6 & 81.3 \\
RRAB & 4{,}566 & 98.8 & 98.0 & 240 & 98.5 & 97.9 \\
RRC & 4{,}631 & 97.1 & 98.1 & 122 & 93.2 & 93.4 \\
RRLYR\_UNRES & 4{,}630 & 96.1 & 93.7 & 210 & 93.0 & 93.8 \\
SIN & 0 & -- & -- & 29 & 71.3 & 62.1 \\
UNCLASSIFIED & 4{,}596 & 66.8 & 48.0 & 162 & 45.9 & 39.5 \\
\bottomrule
\end{tabular}

\end{table}

\paragraph{Learned channels versus raw values.}
Table~\ref{tab:encoder} compares LagFormer ($C=24$) with the same model on raw values
alone ($C=1$), per series and averaged over three seeds of each. The learned channels mainly change where the estimate lands rather than which multiple is found, since on real series the two agree with the catalogue at similar rates. On the series both
models place within 10\% of the reference, the median error with learned channels is $7\%$ lower on
synthetic series and $9\%$ lower against the catalogue period on real ones, and it is the closer of the two on
$56$--$57\%$ of series. The accuracy gain on synthetic series is largest at low
signal-to-noise: $+1.2$ points $[+0.8, +1.5]$ in the lowest SNR quartile against $+0.4$
$[+0.3, +0.6]$ in the highest. On real series the gain is concentrated where it is needed, $+0.8$ $[+0.1, +1.5]$ in the worst-folding quartile ($\theta > 0.46$), where noise and outliers obscure the fold. In the cleanest quartile ($\theta < 0.15$), where the raw values already fold well, $C=1$ is ahead by 1.0 points $[0.5, 1.6]$.

\begin{table}[H]
\caption{Learned channels ($C=24$) against raw values alone ($C=1$), three seeds each. Median
error is $|\log_{10}\hat P - \log_{10}P|$ over the series both models place within 10\%
of the reference (true period on synthetic, catalogue period on real). Ratio: learned channels
over $C=1$, with a 2{,}000-resample paired bootstrap interval. $\Delta$Acc$_{10}$: paired
difference over all series.}
\label{tab:encoder}
\centering
\small
\begin{tabular}{lrrrcrc}
\toprule
 & & \multicolumn{2}{c}{Median error ($10^{-4}$)} & & Encoder & \\
\cmidrule(lr){3-4}
 & $n$ & Encoder & $C{=}1$ & Ratio & closer (\%) & $\Delta$Acc$_{10}$ \\
\midrule
Synthetic & 50{,}432 & 7.47 & 8.04 & 0.930 $[0.923, 0.937]$ & 55.7 & $+0.69$ $[+0.57, +0.81]$ \\
Real & 11{,}983 & 6.99 & 7.67 & 0.912 $[0.898, 0.927]$ & 56.7 & $+0.00$ $[-0.32, +0.33]$ \\
\bottomrule
\end{tabular}

\end{table}

\section{Qualitative Examples}
\label{app:qual}

\makeatletter
\setlength{\@fptop}{0pt}
\setlength{\@fpsep}{8pt plus 1fil}
\setlength{\@fpbot}{0pt plus 1fil}
\makeatother

Each page shows one family: a synthetic series with known period (top three rows) and a
held-out real series (bottom two rows). Both are chosen by a fixed rule
(\texttt{select\_qualitative.py}), not by inspection. The synthetic series is the one,
among up to 160 random test series of the family on which the first stage is correct and
the contraction ends within $10^{-5}$ of the true period, whose correlogram and comb point
at $P$ and not at $P/2$ or $2P$, and whose folded correlogram peak stands highest above its
scatter. The real series has a catalogue fold that is loose but not empty
($0.30\le\theta\le0.60$). Where possible, our full estimate is twice the catalogue period
and folds at least $0.05$ tighter, which happens on 56 held-out series and for 6 of the 13 families.
Folding at $2P$ separates the two halves of the cycle, which a fold at $P$
superimposes, so a lower $\theta$ there is evidence for $2P$. For the other families the
full estimate shares the catalogue harmonic, and at a shared harmonic the two periods fold
alike (median reduction in $\theta$ of 0.000, 99th percentile 0.003, over the 13{,}814 of all 17{,}129 held-out series where they share it for seed 42, before the $\theta<0.7$ condition of Table~\ref{tab:fold}), so
those pages show agreement rather than an improvement. $\theta$ uses 18 phase bins, as in
Table~\ref{tab:fold}.

\begin{figure}[p]
\centering
\includegraphics[width=\linewidth]{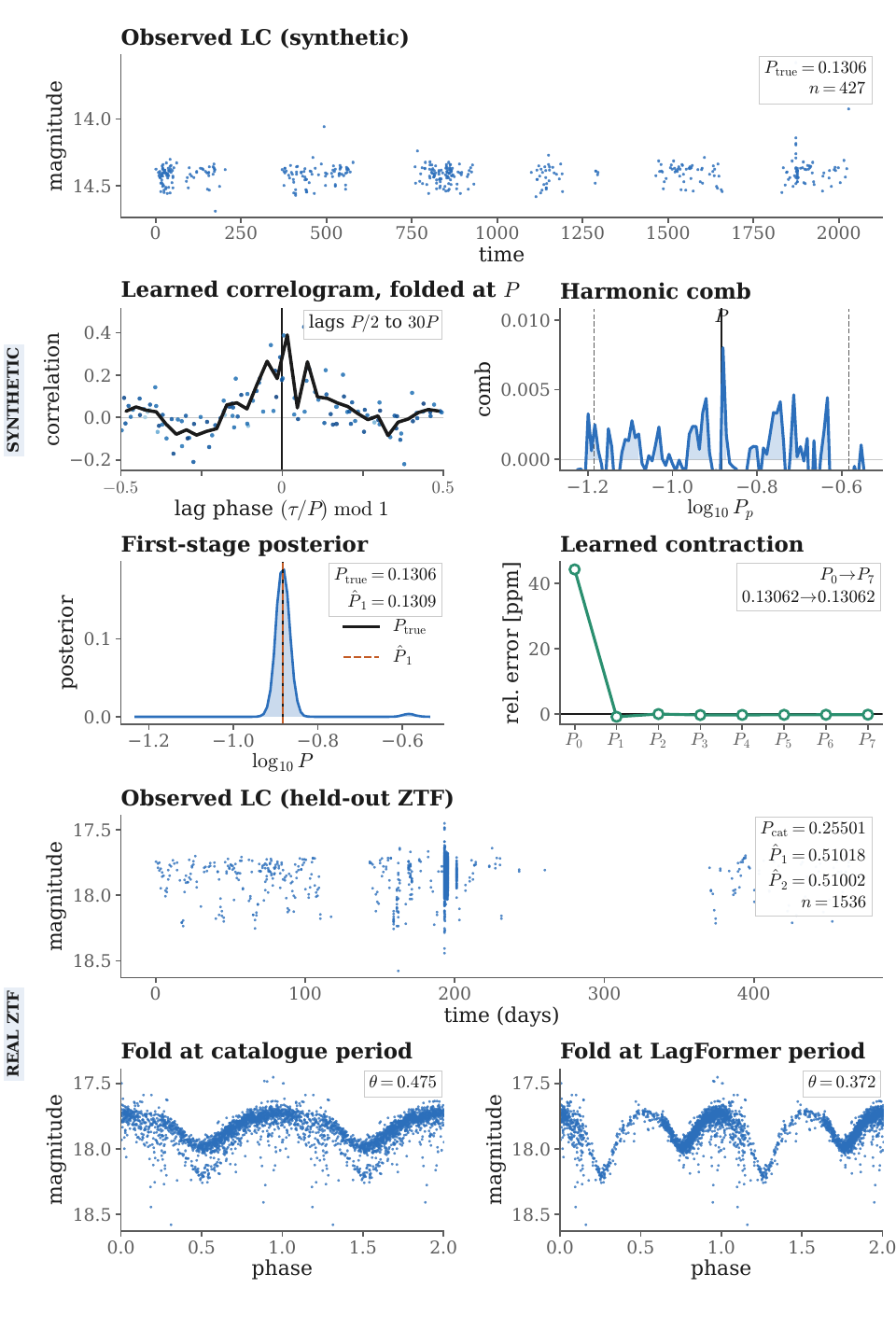}
\caption{EW (W~Ursae Majoris contact binary). \emph{Top}, synthetic: the correlogram at every lag with pairs from $P/2$ to $30P$, folded at $P$ so that all multiples meet at phase $0$ (line: mean); the equal-weight comb; the posterior; and the contraction. \emph{Bottom}, ZTF: our full estimate is $2.00$ times the catalogue period, and $\theta$ is $0.475$ at the catalogue period and $0.372$ at ours.}
\label{fig:qual}
\end{figure}

\begin{figure}[p]
\centering
\includegraphics[width=\linewidth]{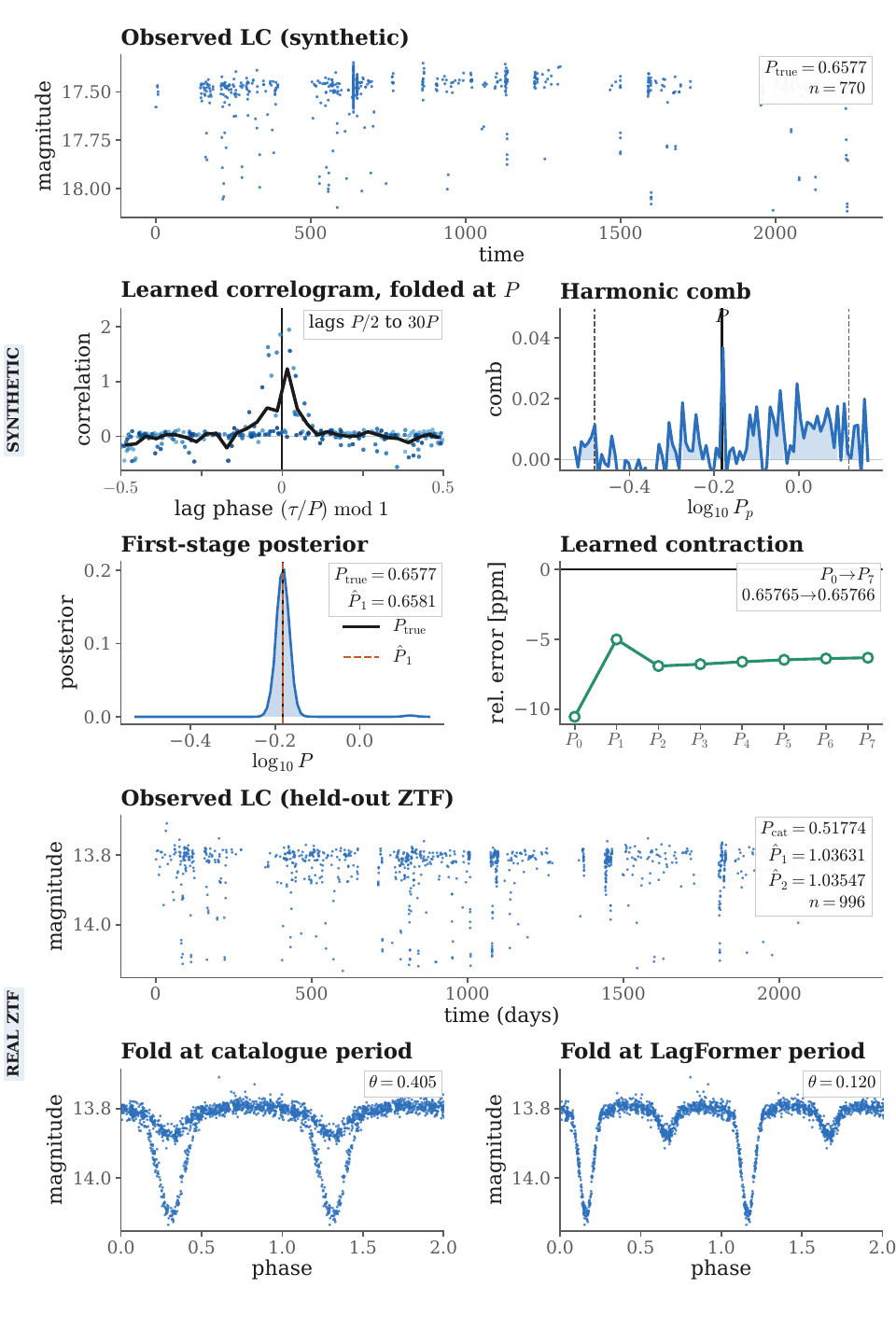}
\caption{EA (Algol-type detached eclipsing binary). Layout as Figure~\ref{fig:qual}. \emph{Bottom}, ZTF: our full estimate is $2.00$ times the catalogue period, and $\theta$ is $0.405$ at the catalogue period and $0.120$ at ours.}
\label{fig:qual-ea}
\end{figure}

\begin{figure}[p]
\centering
\includegraphics[width=\linewidth]{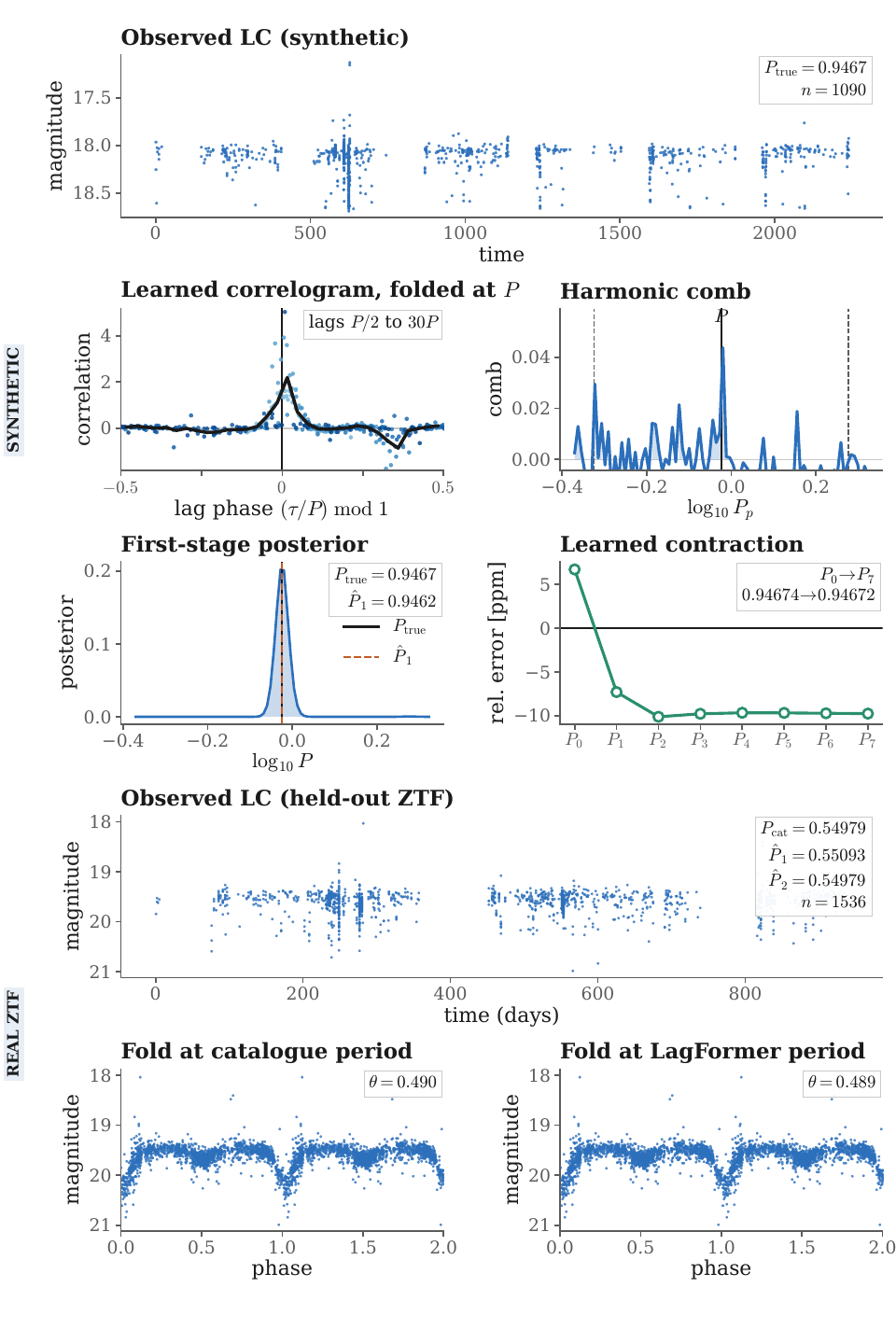}
\caption{EB ($\beta$~Lyrae-type eclipsing binary). Layout as Figure~\ref{fig:qual}. \emph{Bottom}, ZTF: our full estimate agrees with the catalogue period to $1.0$ parts per million, and $\theta$ is $0.490$ at the catalogue period and $0.489$ at ours.}
\label{fig:qual-eb}
\end{figure}

\begin{figure}[p]
\centering
\includegraphics[width=\linewidth]{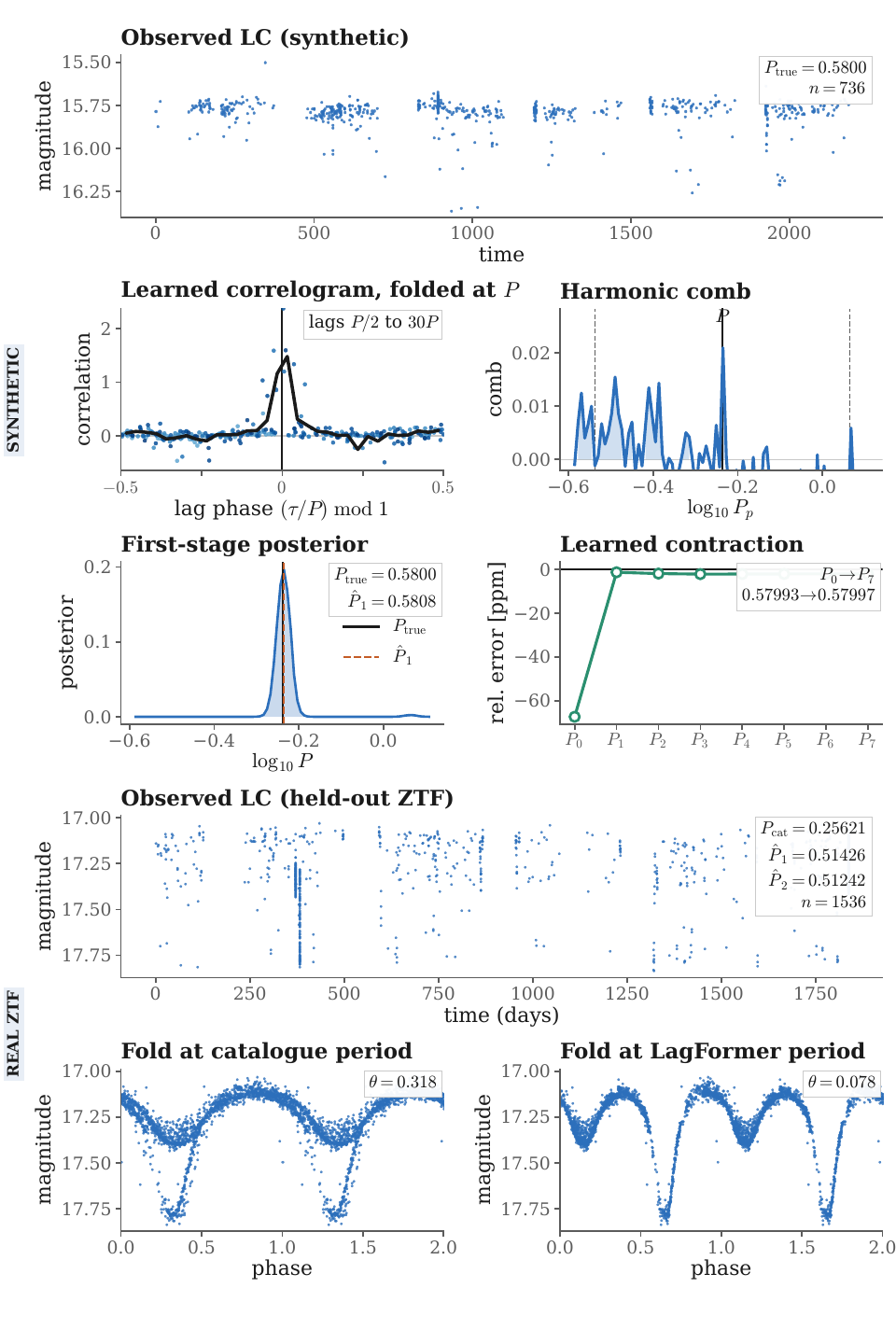}
\caption{ECL\_UNTYPED (eclipsing binary without a type). Layout as Figure~\ref{fig:qual}. \emph{Bottom}, ZTF: our full estimate is $2.00$ times the catalogue period, and $\theta$ is $0.318$ at the catalogue period and $0.078$ at ours.}
\label{fig:qual-ecluntyped}
\end{figure}

\begin{figure}[p]
\centering
\includegraphics[width=\linewidth]{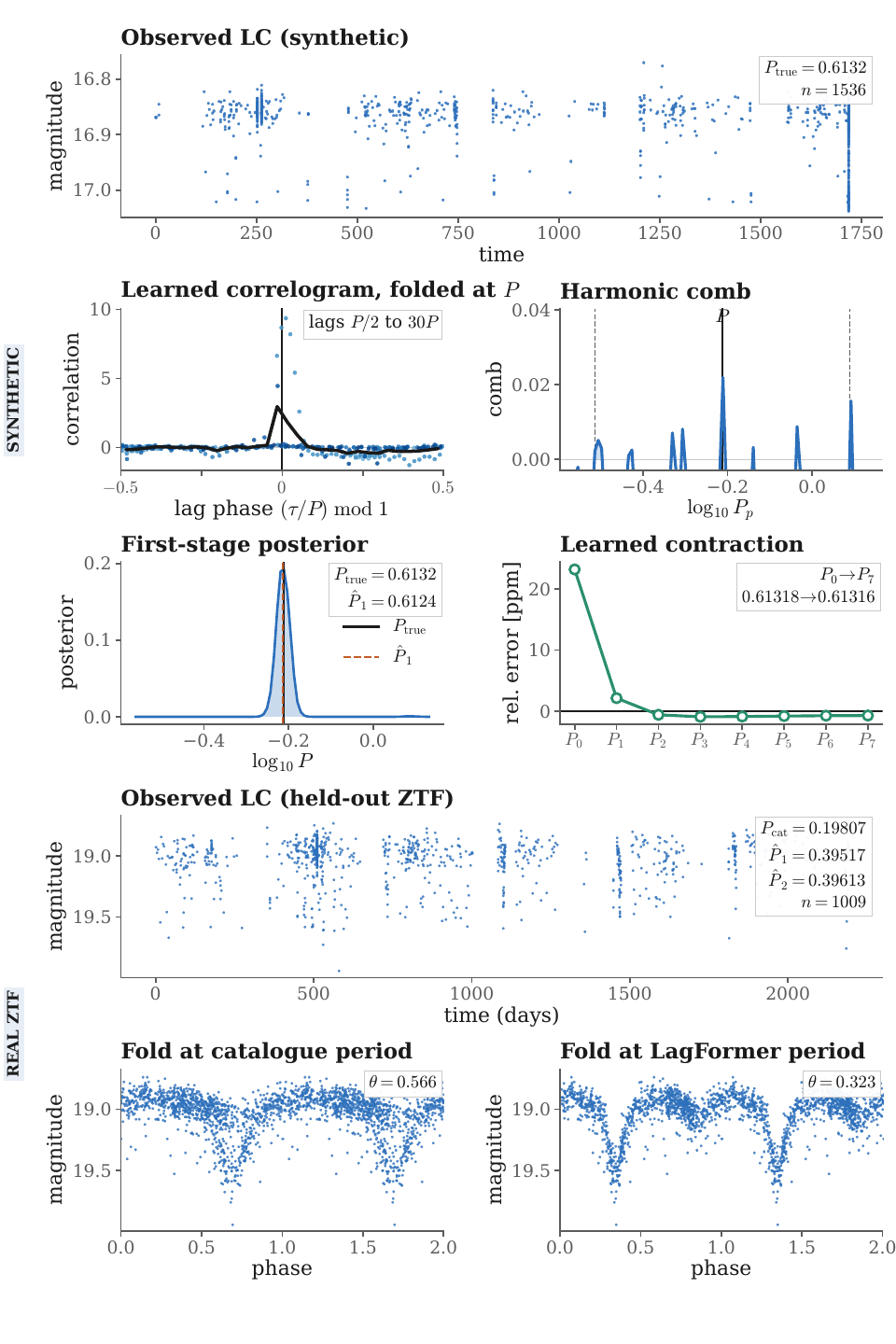}
\caption{BIN\_UNTYPED (binary without a type). Layout as Figure~\ref{fig:qual}. \emph{Bottom}, ZTF: our full estimate is $2.00$ times the catalogue period, and $\theta$ is $0.566$ at the catalogue period and $0.323$ at ours.}
\label{fig:qual-binuntyped}
\end{figure}

\begin{figure}[p]
\centering
\includegraphics[width=\linewidth]{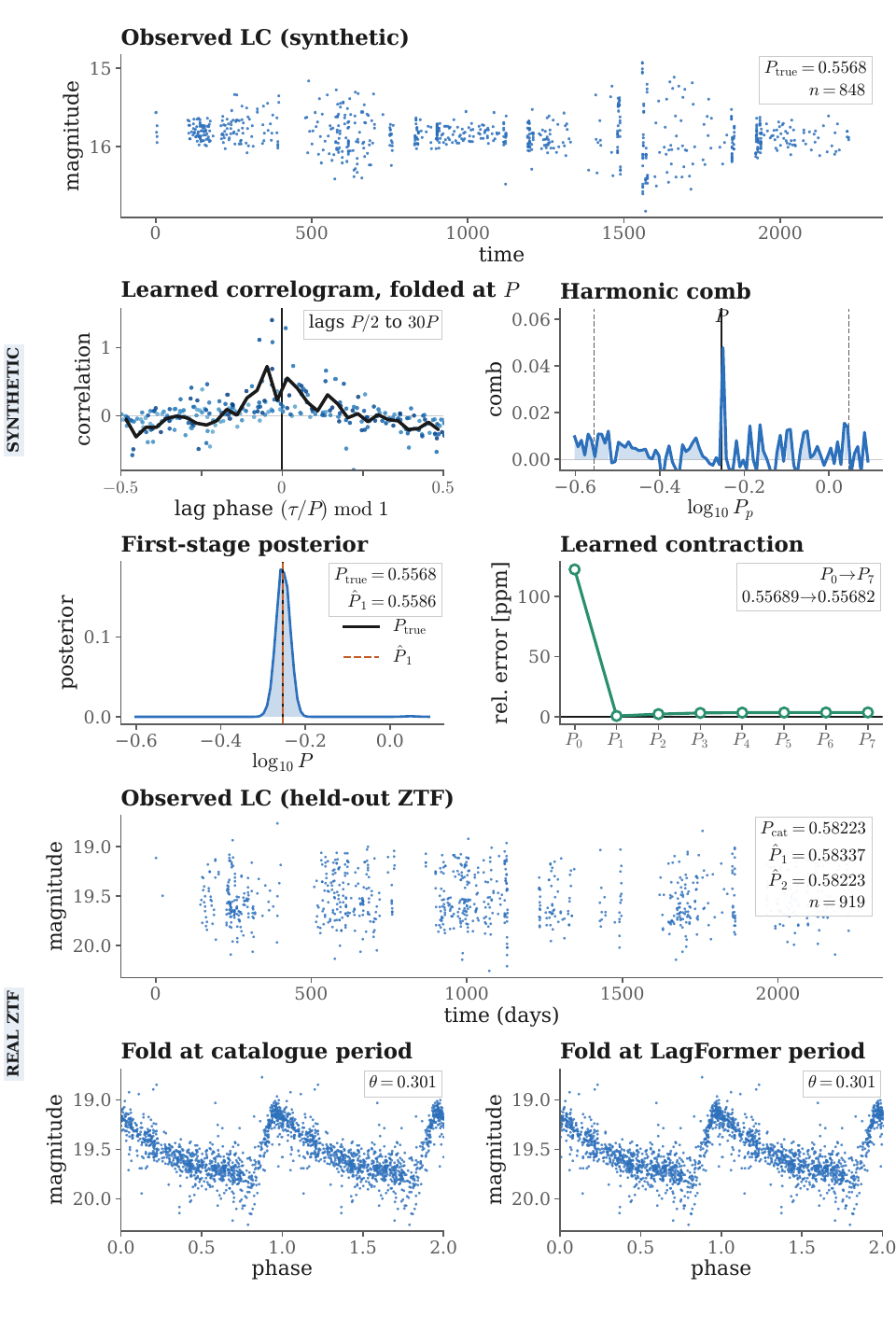}
\caption{RRAB (RR~Lyrae, fundamental mode). Layout as Figure~\ref{fig:qual}. \emph{Bottom}, ZTF: our full estimate agrees with the catalogue period to $3.1$ parts per million, and $\theta$ is $0.301$ at the catalogue period and $0.301$ at ours.}
\label{fig:qual-rrab}
\end{figure}

\begin{figure}[p]
\centering
\includegraphics[width=\linewidth]{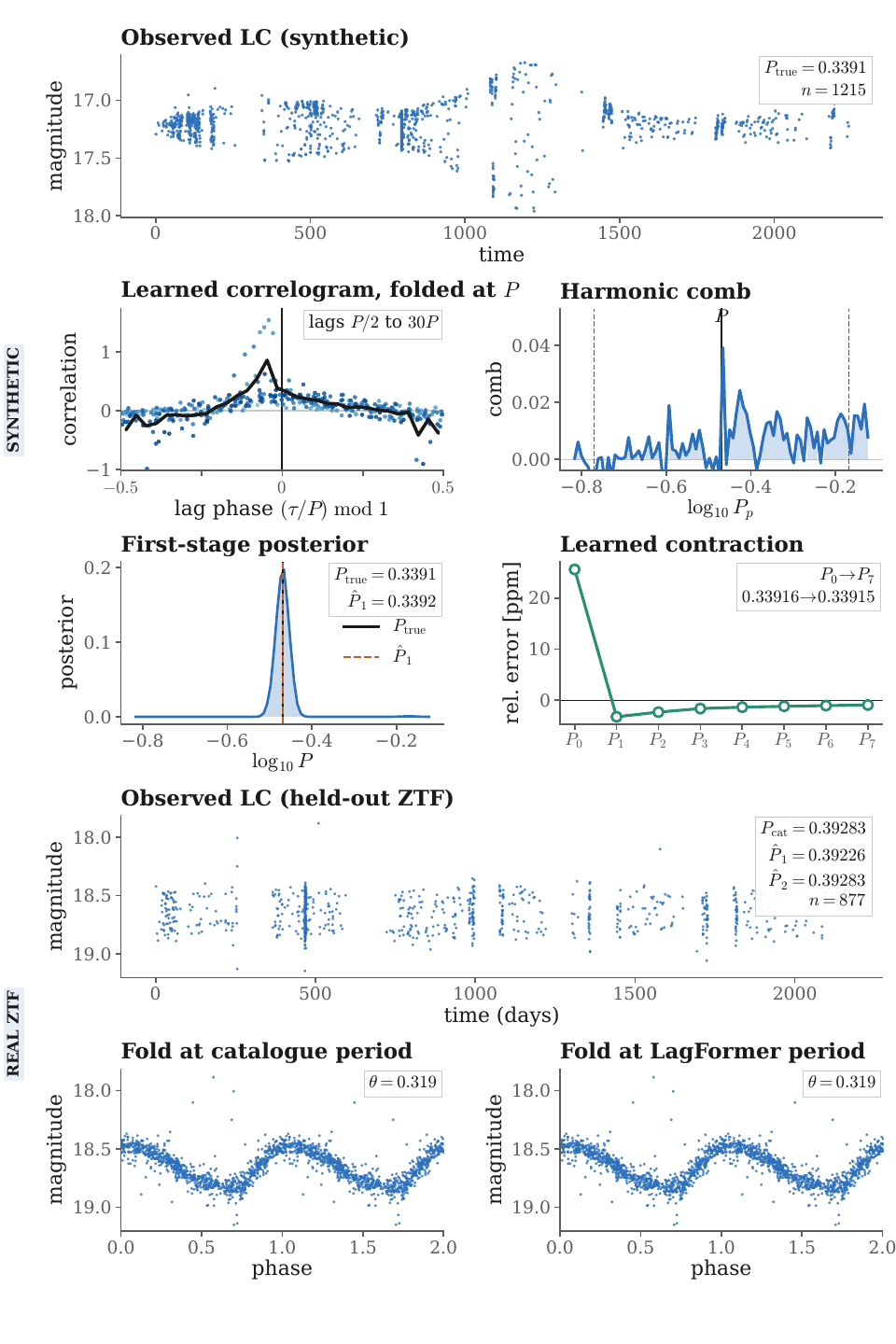}
\caption{RRC (RR~Lyrae, first overtone). Layout as Figure~\ref{fig:qual}. \emph{Bottom}, ZTF: our full estimate agrees with the catalogue period to $1.1$ parts per million, and $\theta$ is $0.319$ at the catalogue period and $0.319$ at ours.}
\label{fig:qual-rrc}
\end{figure}

\begin{figure}[p]
\centering
\includegraphics[width=\linewidth]{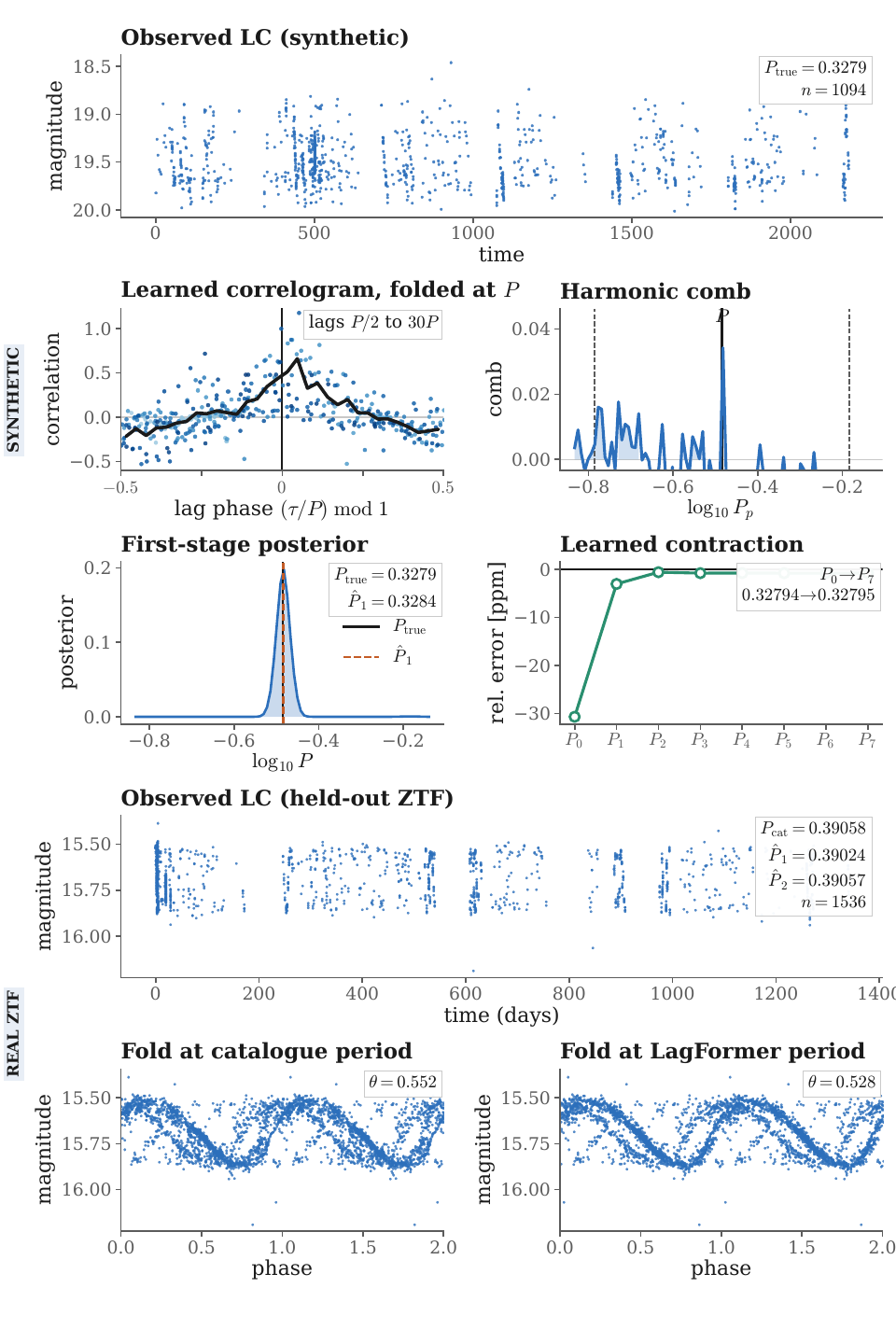}
\caption{RRLYR\_UNRES (RR~Lyrae, mode not resolved). Layout as Figure~\ref{fig:qual}. \emph{Bottom}, ZTF: our full estimate agrees with the catalogue period to $28$ parts per million, and $\theta$ is $0.552$ at the catalogue period and $0.528$ at ours.}
\label{fig:qual-rrlyrunres}
\end{figure}

\begin{figure}[p]
\centering
\includegraphics[width=\linewidth]{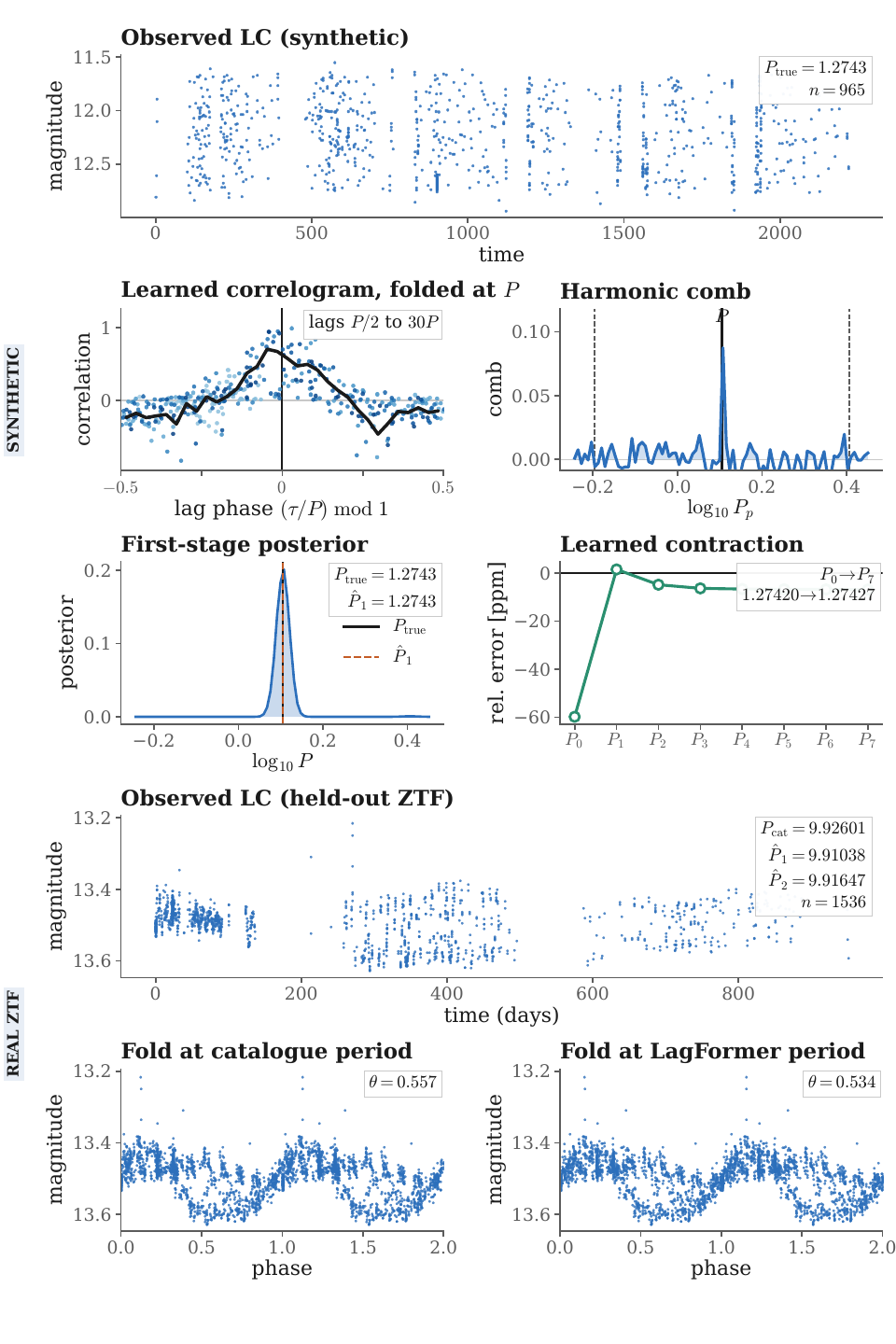}
\caption{CEPH (Cepheid). Layout as Figure~\ref{fig:qual}. \emph{Bottom}, ZTF: our full estimate agrees with the catalogue period to $961$ parts per million, and $\theta$ is $0.557$ at the catalogue period and $0.534$ at ours.}
\label{fig:qual-ceph}
\end{figure}

\begin{figure}[p]
\centering
\includegraphics[width=\linewidth]{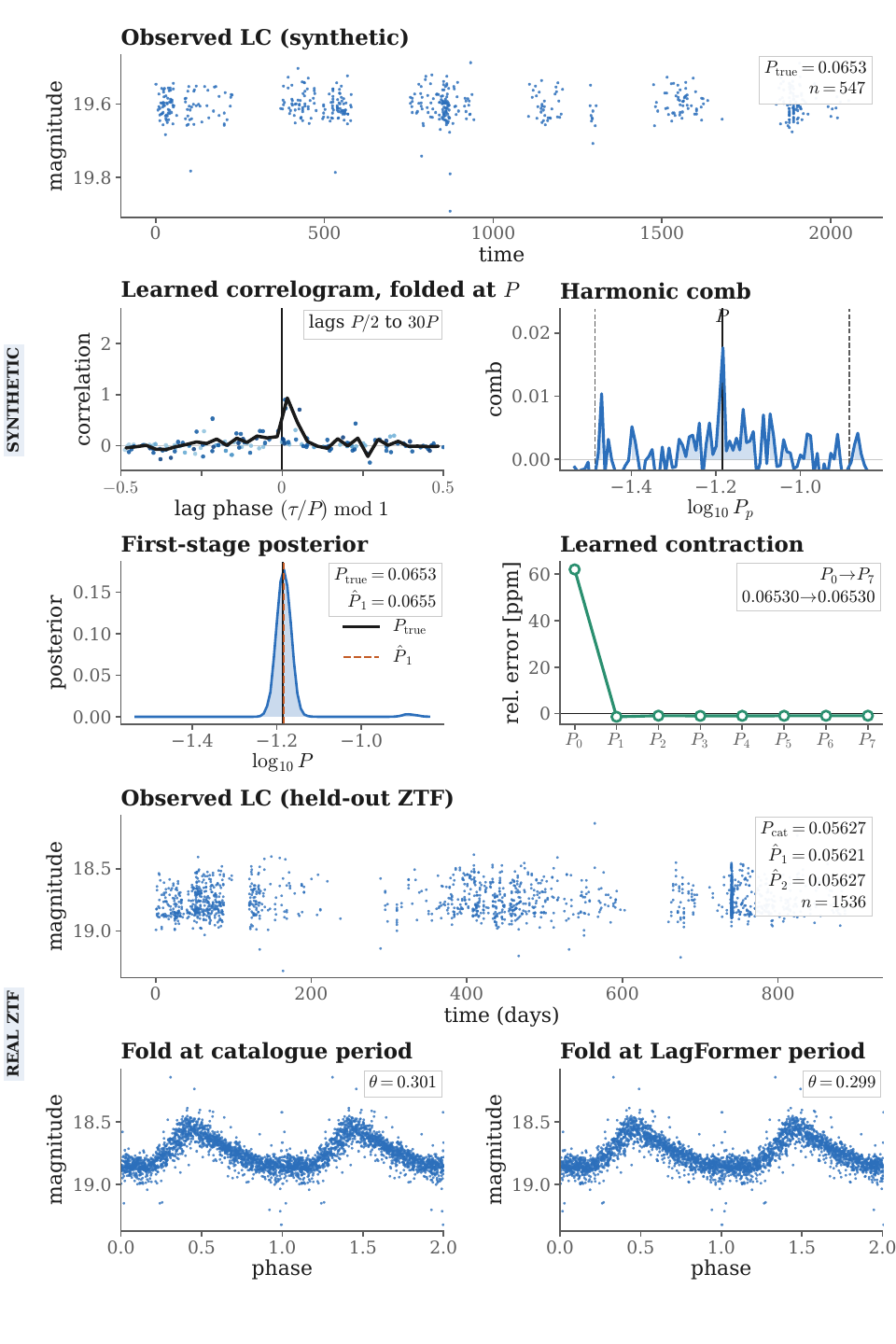}
\caption{DSCT ($\delta$~Scuti). Layout as Figure~\ref{fig:qual}. \emph{Bottom}, ZTF: our full estimate agrees with the catalogue period to $2.1$ parts per million, and $\theta$ is $0.301$ at the catalogue period and $0.299$ at ours.}
\label{fig:qual-dsct}
\end{figure}

\begin{figure}[p]
\centering
\includegraphics[width=\linewidth]{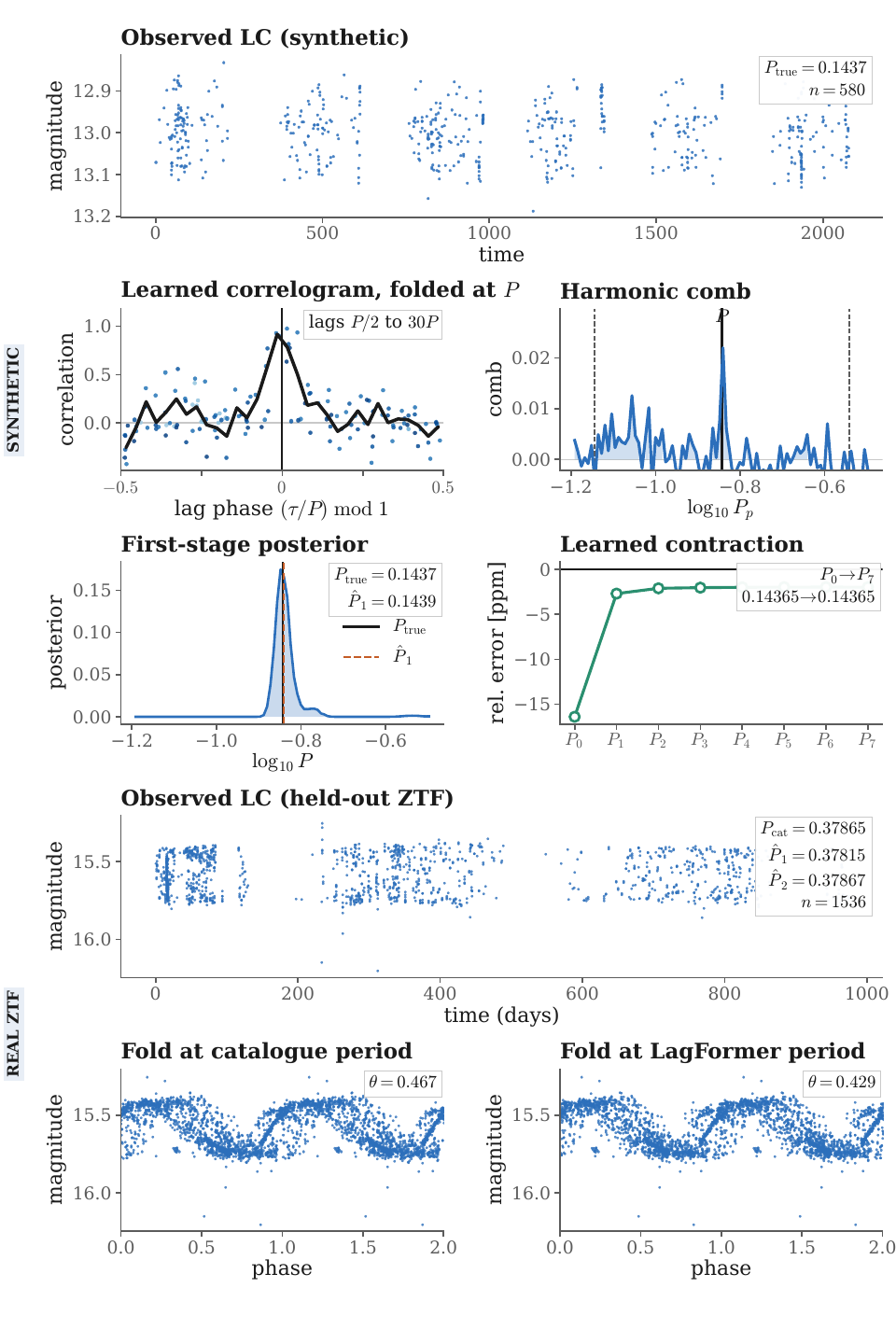}
\caption{PULS\_UNTYPED (pulsator without a type). Layout as Figure~\ref{fig:qual}. \emph{Bottom}, ZTF: our full estimate agrees with the catalogue period to $50$ parts per million, and $\theta$ is $0.467$ at the catalogue period and $0.429$ at ours.}
\label{fig:qual-pulsuntyped}
\end{figure}

\begin{figure}[p]
\centering
\includegraphics[width=\linewidth]{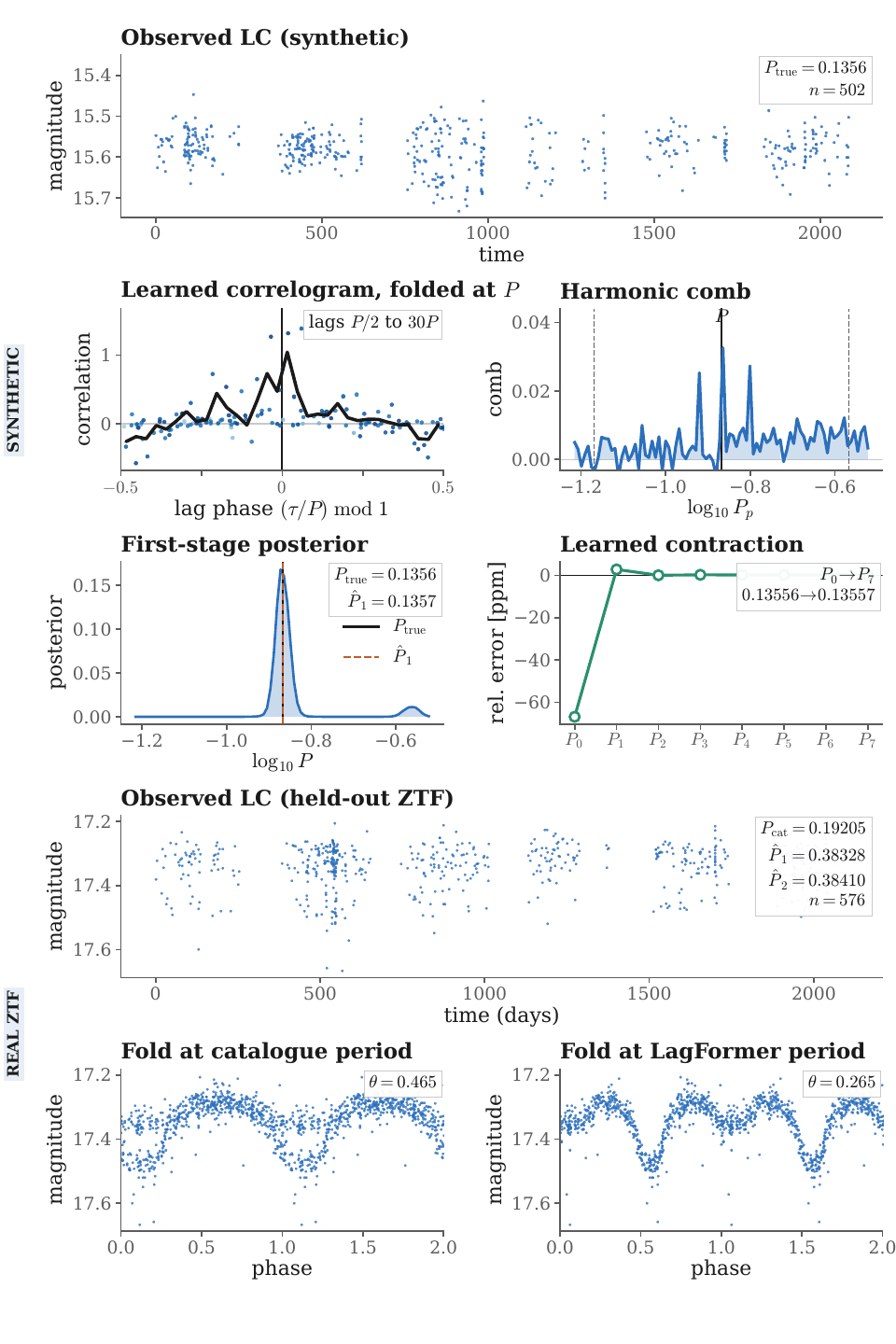}
\caption{PNP\_UNTYPED (periodic, without a type). Layout as Figure~\ref{fig:qual}. \emph{Bottom}, ZTF: our full estimate is $2.00$ times the catalogue period, and $\theta$ is $0.465$ at the catalogue period and $0.265$ at ours.}
\label{fig:qual-pnpuntyped}
\end{figure}

\begin{figure}[p]
\centering
\includegraphics[width=\linewidth]{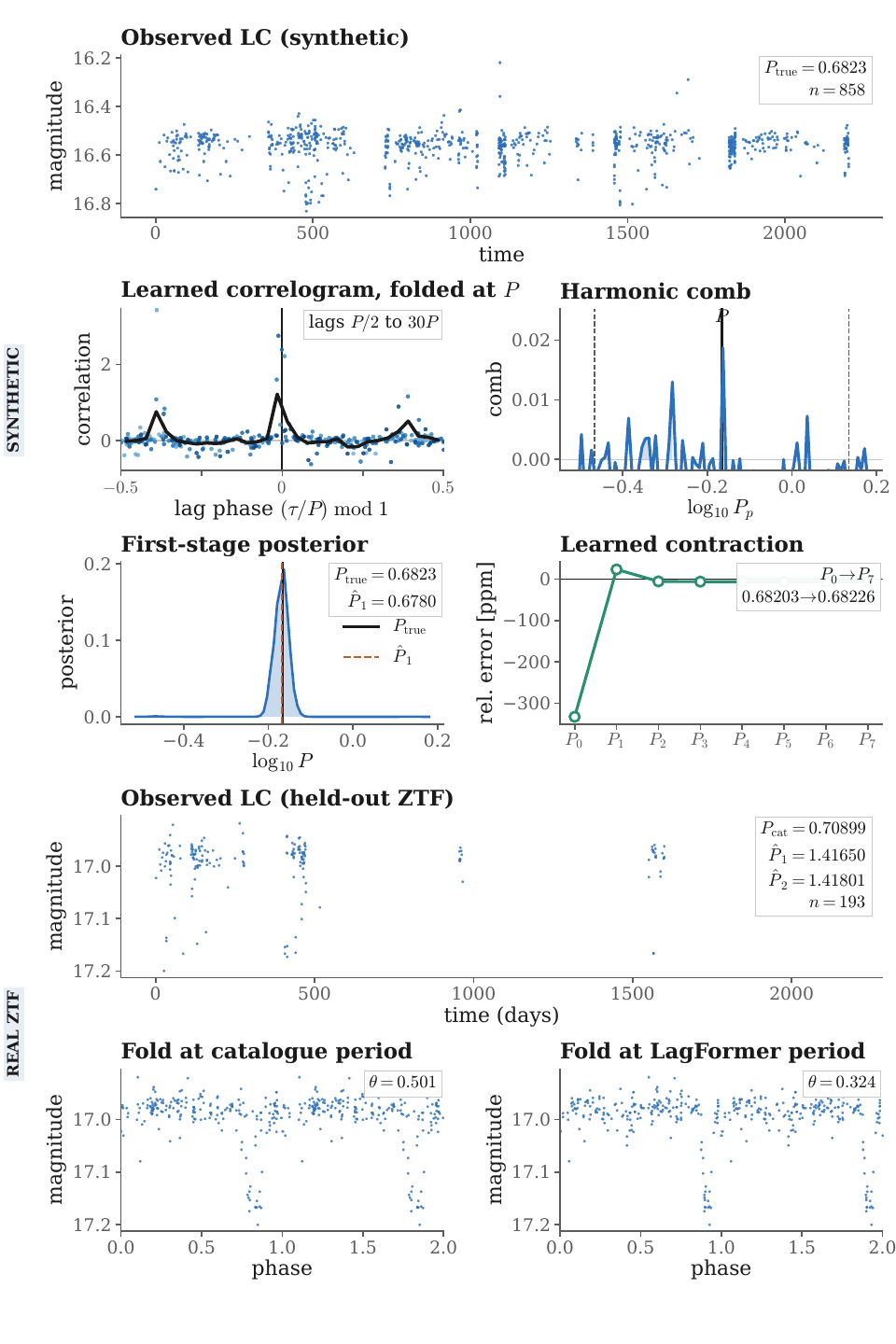}
\caption{UNCLASSIFIED (periodic, no family in the catalogue). Layout as Figure~\ref{fig:qual}. \emph{Bottom}, ZTF: our full estimate is $2.00$ times the catalogue period, and $\theta$ is $0.501$ at the catalogue period and $0.324$ at ours.}
\label{fig:qual-unclassified}
\end{figure}

\makeatletter
\setlength{\@fptop}{0pt plus 1fil}
\makeatother

\section{Synthetic Corpus}
\label{app:data}

The synthetic corpus of Section~\ref{sec:data} is made with the generator of
\citet{Anonymous2026tess}, a companion paper under review that builds and tests it on
light curves from a different survey. This section says what the generator does, what we changed to run it
on ZTF, and the settings chosen for each family.

\paragraph{How a series is made.}
Each synthetic series is built from three real pieces and a small set of settings.
\begin{enumerate}
\item \emph{A shape.} The waveform of one real series, fitted as a smooth function of
phase. Almost all shapes are Fourier series; for long-period series and shapes that
need more than 16 harmonics, a Gaussian process \citep{Rasmussen2006} is also tried and kept if it fits better.
\item \emph{A period and an amplitude.} The period is drawn from the family's own
period distribution. The amplitude is drawn from the family's own amplitude--period
relation.
\item \emph{A donor.} The observation times and error bars of a real ZTF series. The
shape is painted onto these times, and noise at the donor's own level is added.
\item \emph{Six settings} that make the series less ideal, as real series are:
amplitude changes over time ($\eta$), slow correlated noise ($\rho$) with a correlation
time $\tau$, drift of the phase ($\delta$), a second pulsation mode ($\beta$, used for
DSCT only), and a spread $h$ that lets these settings vary from series to series.
\end{enumerate}
The period used to paint the series is its only label.

\paragraph{How the settings are chosen.}
The settings are not tuned by hand. For each family, the generator measures four
quantities on the real series and on synthetic series, using the same code for both:
\emph{fold quality} $\bar\theta$ (how cleanly the series folds at its period; lower is
cleaner), \emph{residual scatter} $s$ (what is left after the shape is removed),
\emph{noise-to-amplitude} $w$, and \emph{recovery} $R$ (how often a standard period
search finds the period or a simple multiple of it). It then searches a grid of
settings and keeps, for each family, the one that
(i) folds no more cleanly than the real family, with a small margin;
(ii) keeps recovery at least $0.9\times$ the real value, so the period is still in
the data; and
(iii) is otherwise closest to the real family.
The choice is then checked on a fresh draw of 2{,}000 series per family. In short,
each synthetic family is made \emph{no easier} than the same family in the survey.

\paragraph{What we changed for ZTF.}
The generator's code, measures, selection rule and setting grids are unchanged. The
parts that read the survey were adapted, because ZTF \citep{Bellm2019} sees a source about
once a night for about 2{,}200 days, while the original survey sees it every two minutes
for 25 days.
Tables~\ref{tab:synth-clean}--\ref{tab:synth-grid} list every fixed setting of the run,
one table per stage, and mark the ones we changed. Three changes need a reason.
\begin{itemize}
\item \emph{A finer period for each real series.} With the coarse step alone, the phase
drifts by up to 0.1 cycle over the ZTF baseline, which blurs narrow eclipses in the
fitted shapes.
\item \emph{A series joins its family only if it folds.} The same rule is applied to every
real-side number the generator reads, so it is calibrated to the same series it copies.
Without it, the target spread of fold quality for ECL\_UNTYPED would be $0.58$ instead
of $0.24$.
\item \emph{Noise from same-night pairs.} The original method differences consecutive points
at a regular cadence, which ZTF does not have. It is undefined for 44\% of series.
\end{itemize}
The held-out real series of Section~\ref{sec:data} are excluded from the shapes, the
donors, and every statistic the generator reads.

\begin{table}[H]
\caption{Cleaning. A point is removed only if it is far from a model of the series and nothing confirms it. Rows marked $^\dagger$ were changed for ZTF; all other settings in Tables~\ref{tab:synth-clean}--\ref{tab:synth-grid} are as in \citet{Anonymous2026tess}.}
\label{tab:synth-clean}
\centering
\small
\begin{tabularx}{\linewidth}{@{}p{0.42\linewidth}X@{}}
\toprule
Setting & Value \\
\midrule
Point limits$^\dagger$ & error bar $<1.0$\,mag; $8<m<23$; at least 50 points left \\
Flag threshold, with / without a period & $4.5$ / $6.0$ times the local scatter \\
Variance needed to trust a period & 20\% \\
Phase-model nodes; bandwidths$^\dagger$ & 256; $\{0.012, 0.025, 0.05, 0.10\}$ in phase \\
Bandwidth penalty; reweighting; iterations & $3/n_h$; Tukey biweight \citep{Beaton1974} at 6\,MAD; 2 \\
Phase-error scale$^\dagger$ & 0.008 \\
Reference without a trusted period$^\dagger$ & weighted mean of 4 neighbours on each side \\
What clears a flagged point$^\dagger$ & a same-sign excursion on the same night ($\le 0.3$\,d) \\
Always removed$^\dagger$ & bad flux or S/N; outlying error bar; level shifts \\
\bottomrule
\end{tabularx}
\end{table}
\begin{table}[H]
\caption{Period, fold quality, recovery and noise. $T$ is the baseline of a series and $n_{\rm cyc}$ the number of cycles it covers.}
\label{tab:synth-period}
\centering
\small
\begin{tabularx}{\linewidth}{@{}p{0.42\linewidth}X@{}}
\toprule
Setting & Value \\
\midrule
Period refinement$^\dagger$ & $\pm\min(40, n_{\rm cyc}/2)$ steps of $1/(5T)$, then $1/(50T)$ \\
Phase bins; bin origins for $\bar\theta$ & 15; 96 \\
Family membership$^\dagger$ & label and $\bar\theta \le 0.70$ \\
Recovery search range; step & $0.4P$--$2.5P$; $1/(4T)$ \\
Recovery search size (max.)$^\dagger$ & 400{,}000 trial frequencies \\
Multiples counted; tolerance; bar & $\{\tfrac13, \tfrac12, 1, 2, 3\}$; 10\%; $0.9\times$ real \\
Real series per family for the bar & up to 1{,}200 \\
Amplitude bins; minimum per bin & $25\times 2^{0,\dots,7}$; 5 \\
Noise-floor constant; detection gate & 3.0; amplitude $\ge 3\times$ the noise of a bin mean \\
White-noise estimate$^\dagger$ & same-night pairs ($\le 0.3$\,d), at least 30 per series \\
\bottomrule
\end{tabularx}
\end{table}
\begin{table}[H]
\caption{Fitted shapes.}
\label{tab:synth-shape}
\centering
\small
\begin{tabularx}{\linewidth}{@{}p{0.42\linewidth}X@{}}
\toprule
Setting & Value \\
\midrule
Fourier orders; ridge & $\{2,4,6,8,12,16\}$; $10^{-4}$ \\
Cross-validation & 5 contiguous time blocks \\
Gaussian process tried for$^\dagger$ & long periods; shapes that need order 16 \\
Gaussian-process cells (fit / predict); restarts & 200 / 600; 2 \\
Scatter bins & ${\rm clip}(\lfloor N/100\rfloor, 40, 200)$ \\
Fallback & 40-bin median if $\chi^2_{\rm red}>5$ or coverage $<0.8$ \\
Quality check & coverage $\ge 0.8$ of 25 bins, S/N $\ge 3$, $\chi^2_{\rm red}\le 5$ \\
Shape grid; normaliser & 200 points; 99.5th minus 0.5th percentile \\
\bottomrule
\end{tabularx}
\end{table}
\begin{table}[H]
\caption{Painting a series.}
\label{tab:synth-paint}
\centering
\small
\begin{tabularx}{\linewidth}{@{}p{0.42\linewidth}X@{}}
\toprule
Setting & Value \\
\midrule
Period distribution & density in $\log P$, Scott bandwidth \citep{Scott1992} $\times 1.3$, padded 0.2\,dex \\
Period range$^\dagger$ & 0.02--800\,d \\
Amplitude range & family's 0.5--99.5th percentile, redrawn if outside \\
Shape depth gate & peak-to-peak $\ge 2\times$ the real scatter \\
Shape warp & clipped to $\pm 0.4$ \\
Donor candidates & 25 nearest in white-noise level \\
Amplitude change & 4 sinusoids, 0.5--2.5 cycles per series \\
Second modes (DSCT) & 2--3; offsets $\mathcal U(0.05, 0.40)$; ratios $\mathcal U(0.45, 0.95)$ \\
Glitch amplitude; rate$^\dagger$ & $\pm\,\mathcal U(4,8)\times$ noise; share removed by cleaning \\
Held-out series$^\dagger$ & 10\% of each family, excluded everywhere \\
\bottomrule
\end{tabularx}
\end{table}
\begin{table}[H]
\caption{The search. Each family's six settings are chosen from these grids by the rule above; Table~\ref{tab:synth-settings} gives the values chosen.}
\label{tab:synth-grid}
\centering
\small
\begin{tabularx}{\linewidth}{@{}p{0.32\linewidth}p{0.06\linewidth}X@{}}
\toprule
Setting &  & Values \\
\midrule
Amplitude change & $\eta$ & $0, .05, .10, .15, .20, .30, .45, .60, .80, 1.0, 1.3$ \\
Slow correlated noise & $\rho$ & $0, .02, .05, .10, .15, .25, .40, .60, .85$ \\
Its correlation time & $\tau/T$ & $.003, .008, .02, .05, .15$ \\
Phase drift & $\delta$ & $0, .01, .03, .06, .12, .20$ \\
Second mode (DSCT only) & $\beta$ & $0, .35, .70, 1.0$ \\
Series-to-series spread & $h$ & $0, .4, .8, 1.2, 1.6, 2.0$ \\
\midrule Series per setting; margin$^\dagger$ & & 600; 0.02 (0.05 for RRC) \\
Confirmation$^\dagger$ & & 24 best settings, 2{,}000 new series each \\
Series per family; split$^\dagger$ & & 46{,}154; 80/10/10 by shape \\
\bottomrule
\end{tabularx}
\end{table}

\paragraph{Settings for each family.}
Table~\ref{tab:synth-settings} lists, for each of the 13 families, the real series
behind it and the chosen settings. Table~\ref{tab:synth-check} gives the check on
the generated series. The \emph{Folds} column shows how hard each family is at ZTF
depth: 97\% of RRAB series fold cleanly, but only 8\% of DSCT series. Every family meets every requirement: fold quality is
$1.02$--$1.21\times$ the real value (harder), residual scatter is at least
$1.08\times$ the real value, noise-to-amplitude is within $8\%$ of the real value,
and recovery is at least $0.97\times$ the real value.

The settings follow the real series. Families that mix several kinds of source
(PNP\_UNTYPED, ECL\_UNTYPED, UNCLASSIFIED) get strong amplitude change
($\eta = 0.30$--$0.45$). Families with one clear mechanism (RRAB, EA, EW) get little.
The short-period pulsators DSCT and RRC get a short noise correlation time
($\tau/T = 0.003$, about a week). DSCT is the only family where the second-mode
setting applies, and the search turned it off ($\beta = 0$).

\begin{table}[H]
\caption{Real series and chosen settings for each synthetic family. \emph{Series}:
real series that pass the fold rule and are not held out. \emph{Shapes}: fitted
shapes available to the family. \emph{Folds}: share of the family's labelled series
that pass the fold rule ($\bar\theta \le 0.70$). \emph{Period}: 10th--90th percentile of the
family's period distribution, in days. $\eta$: amplitude change; $\rho$: share of
slow correlated noise; $\tau/T$: its correlation time as a fraction of the baseline;
$\delta$: phase drift; $\beta$: second-mode strength (DSCT only); $h$: series-to-series
spread of the settings.}
\label{tab:synth-settings}
\centering
\small
\setlength{\tabcolsep}{4pt}
\begin{tabular}{lrrrcrrrrrr}
\toprule
Family & Folds (\%) & Series & Shapes & Period (d) & $\eta$ & $\rho$ & $\tau/T$ & $\delta$ & $\beta$ & $h$ \\
\midrule
BIN\_UNTYPED & 70.0 & 20{,}442 & 20{,}872 & 0.154--1.29 & 0.05 & 0.00 & 0.150 & 0.01 & -- & 1.2 \\
CEPH & 86.0 & 274 & 300 & 1.86--20.7 & 0.00 & 0.00 & 0.150 & 0.03 & -- & 0.0 \\
DSCT & 7.9 & 1{,}673 & 1{,}674 & 0.0475--0.0923 & 0.30 & 0.05 & 0.003 & 0.00 & 0.00 & 1.2 \\
EA & 95.5 & 2{,}949 & 2{,}991 & 0.363--2.25 & 0.10 & 0.02 & 0.008 & 0.01 & -- & 0.0 \\
EB & 99.9 & 813 & 815 & 0.446--1.22 & 0.05 & 0.02 & 0.050 & 0.01 & -- & 0.0 \\
ECL\_UNTYPED & 11.9 & 17{,}420 & 17{,}936 & 0.163--5.89 & 0.30 & 0.10 & 0.050 & 0.00 & -- & 0.0 \\
EW & 75.6 & 70{,}622 & 70{,}804 & 0.127--0.318 & 0.10 & 0.02 & 0.150 & 0.00 & -- & 1.6 \\
PNP\_UNTYPED & 21.9 & 32{,}402 & 32{,}899 & 0.136--6.21 & 0.45 & 0.02 & 0.150 & 0.03 & -- & 0.0 \\
PULS\_UNTYPED & 31.1 & 2{,}462 & 2{,}521 & 0.0577--75.6 & 0.00 & 0.10 & 0.020 & 0.01 & -- & 1.2 \\
RRAB & 97.2 & 2{,}151 & 2{,}158 & 0.475--0.657 & 0.10 & 0.02 & 0.150 & 0.00 & -- & 0.8 \\
RRC & 99.8 & 1{,}023 & 1{,}102 & 0.279--0.392 & 0.10 & 0.00 & 0.003 & 0.01 & -- & 1.2 \\
RRLYR\_UNRES & 88.7 & 1{,}847 & 1{,}887 & 0.35--0.687 & 0.05 & 0.02 & 0.150 & 0.01 & -- & 1.6 \\
UNCLASSIFIED & -- & 1{,}151 & 1{,}184 & 0.134--16.9 & 0.45 & 0.10 & 0.008 & 0.01 & -- & 0.0 \\
\bottomrule
\end{tabular}

\end{table}

\begin{table}[H]
\caption{Check on the generated series, 2{,}000 per family. $\bar\theta$: median fold
quality (lower is cleaner), real and synthetic. The other columns are synthetic over
real: $s$ residual scatter, $w$ noise-to-amplitude. $R$: recovery rate. A family is
accepted when the $\bar\theta$ and $s$ ratios are at least 1, the $w$ ratio is close
to 1, and synthetic $R$ is at least $0.9\times$ real $R$.}
\label{tab:synth-check}
\centering
\small
\begin{tabular}{lrrrrrrr}
\toprule
 & \multicolumn{3}{c}{$\bar\theta$} & $s$ & $w$ & \multicolumn{2}{c}{$R$} \\
\cmidrule(lr){2-4}\cmidrule(lr){7-8}
Family & Real & Synth. & Ratio & Ratio & Ratio & Real & Synth. \\
\midrule
BIN\_UNTYPED & 0.254 & 0.261 & 1.028 & 1.08 & 1.02 & 0.980 & 0.981 \\
CEPH & 0.102 & 0.123 & 1.209 & 1.39 & 1.06 & 0.971 & 0.995 \\
DSCT & 0.426 & 0.470 & 1.104 & 1.20 & 1.01 & 0.987 & 0.966 \\
EA & 0.249 & 0.254 & 1.020 & 1.11 & 1.05 & 0.992 & 0.992 \\
EB & 0.146 & 0.159 & 1.090 & 1.31 & 1.00 & 1.000 & 0.998 \\
ECL\_UNTYPED & 0.360 & 0.377 & 1.048 & 1.22 & 1.00 & 0.953 & 0.977 \\
EW & 0.206 & 0.223 & 1.087 & 1.21 & 1.00 & 0.992 & 0.964 \\
PNP\_UNTYPED & 0.505 & 0.552 & 1.092 & 1.27 & 1.01 & 0.941 & 0.967 \\
PULS\_UNTYPED & 0.294 & 0.311 & 1.055 & 1.29 & 1.08 & 0.916 & 0.930 \\
RRAB & 0.101 & 0.106 & 1.053 & 1.15 & 1.00 & 0.986 & 0.994 \\
RRC & 0.121 & 0.131 & 1.084 & 1.19 & 1.01 & 0.989 & 0.987 \\
RRLYR\_UNRES & 0.134 & 0.142 & 1.061 & 1.09 & 1.01 & 0.973 & 0.970 \\
UNCLASSIFIED & 0.574 & 0.625 & 1.089 & 1.14 & 1.05 & 0.890 & 0.926 \\
\bottomrule
\end{tabular}

\end{table}

\paragraph{The delivered set.}
With these settings we draw 600{,}002 series, the same number for each of the 13
families, so the family sizes in the training data tell a model nothing. They use
98{,}066 distinct shapes, and the split into training, validation and test is by
shape (Section~\ref{sec:data}). The split gives 479{,}747 training, 60{,}028 validation and 60{,}227 test series. Donors are shared across the split, with 90.4\% of test donors also used in training. The median series has 934 observations over 2{,}059 time units, about 4{,}900 cycles, and periods run from 0.03 to 119.7 time units. The set is a larger draw from the same settings,
shapes and donors as the checked series of Table~\ref{tab:synth-check}. Three families are not generated. For accretors and
the sinusoidal bucket, the fitted shapes do not match the real series well (peak-to-peak
depth $0.81$ and $0.84$ of the data). The long-period family has so few cycles per
series that its statistics are unstable. The unclassified family consists of
unlabelled series that pass the same fold rule and go through the same steps.

\end{document}